\documentclass[11pt,letterpaper]{article}
\usepackage[margin=1in]{geometry}
\usepackage[T1]{fontenc}
\usepackage{lmodern}
\usepackage{microtype}
\usepackage{amsmath,amssymb,mathtools,amsthm}
\usepackage{graphicx}
\usepackage{booktabs}
\usepackage{subcaption}
\usepackage{algorithm}
\usepackage{algpseudocode}
\usepackage[round,authoryear]{natbib}
\usepackage[hyphens]{url}
\usepackage{aliascnt}
\usepackage{adjustbox}
\usepackage[section]{placeins}
\usepackage{caption}
\newenvironment{restated}[1]{%
  \par\medskip\noindent\textbf{#1.}\ \itshape
}{\par\medskip}

\allowdisplaybreaks[2]
\theoremstyle{plain}
\newtheorem{theorem}{Theorem}[section]
\newaliascnt{lemma}{theorem}
\newtheorem{lemma}[lemma]{Lemma}
\aliascntresetthe{lemma}
\newaliascnt{corollary}{theorem}
\newtheorem{corollary}[corollary]{Corollary}
\aliascntresetthe{corollary}
\newaliascnt{proposition}{theorem}
\newtheorem{proposition}[proposition]{Proposition}
\aliascntresetthe{proposition}

\theoremstyle{definition}
\newaliascnt{definition}{theorem}
\newtheorem{definition}[definition]{Definition}
\aliascntresetthe{definition}
\theoremstyle{remark}
\newaliascnt{remark}{theorem}
\newtheorem{remark}[remark]{Remark}
\aliascntresetthe{remark}

\newcommand{\ALG}{\operatorname{ALG}}

\newcommand{\OPTW}{\operatorname{OPT}_{w}}

\usepackage[hidelinks]{hyperref}
\usepackage{cleveref}
\crefname{lemma}{lemma}{lemmas}
\Crefname{lemma}{Lemma}{Lemmas}
\crefname{corollary}{corollary}{corollaries}
\Crefname{corollary}{Corollary}{Corollaries}
\crefname{proposition}{proposition}{propositions}
\Crefname{proposition}{Proposition}{Propositions}
\crefname{definition}{definition}{definitions}
\Crefname{definition}{Definition}{Definitions}
\crefname{remark}{remark}{remarks}
\Crefname{remark}{Remark}{Remarks}
\crefname{theorem}{theorem}{theorems}
\Crefname{theorem}{Theorem}{Theorems}

\title{Robustness from Execution Structure in Learning-Augmented Non-Clairvoyant Scheduling}
\date{}
\author{
  Meiqi Tu, Anbang Liu, and Max Z.J. Shen\\[0.5em]
  \normalsize Department of Data and Systems Engineering, The University of Hong Kong\\[0.25em]
  \small\texttt{tumeiqi24@connect.hku.hk, anbang@hku.hk, maxshen@hku.hk}
}

\hypersetup{
  pdftitle={Robustness from Execution Structure in Learning-Augmented Non-Clairvoyant Scheduling},
  pdfsubject={Robustness from Execution Structure in Learning-Augmented Non-Clairvoyant Scheduling},
  pdfkeywords={learning-augmented algorithms, non-clairvoyant scheduling, consistency, robustness, weighted completion time}
}

\begin{document}

\maketitle

\begin{abstract}
Learning-augmented non-clairvoyant scheduling uses machine-learned predictions to reduce completion times, yet prior work analyzes consistency and robustness one algorithm at a time. We shift the analysis to \emph{execution structure}, characterizing the performance guarantees implied directly by observable constraints on service allocation, independently of how predictions are trained or updated. For single-machine total weighted completion time, we introduce the \emph{service envelope}, which bounds each job's weight-normalized service within a factor $\beta\ge 1$ of the least-served unfinished job. On every weighted instance, we determine the exact minimum and supremum cost over all non-idling executions respecting this envelope, proving a sharp uniform worst-case ratio of $2\sqrt{\beta}$. Holding $\beta$ fixed, we compare nested floor-boost classes that allow repeated versus single exclusive priority grants per job. Repeated boosts retain the $2\sqrt{\beta}$ ratio, whereas one boost preserves the minimum cost on every instance while strictly lowering the worst-case ratio for all $\beta>1$. We characterize this improvement exactly, tightening the single-signal algorithm's robustness bound from $1+\beta$ to an exact ratio asymptotic to $2\sqrt{\beta}$, and show that both class bounds are saturated by causal rules. Experiments on Alibaba PAI and Google Borg traces confirm that the envelope shields against misaligned ML forecasts while separating worst-case structural guarantees from average-case cost.
\end{abstract}

\section{Introduction}
\label{sec:introduction}

Modern computing systems increasingly rely on machine learning (ML) models to guide resource allocation, for example, predicting job runtimes from submission features to prioritize short tasks in shared cloud and AI clusters \citep{purohit2018improving, jiang2026atlas}. While accurate forecasts can substantially improve efficiency, learned models inevitably encounter noise, distribution shift, and occasional severe mispredictions. \emph{Learning-augmented algorithms} address this tension by integrating ML predictions into online decision-making while preserving worst-case safeguards against arbitrary prediction errors~\citep{borodin1998online,mitzenmacher2022algorithms}. In this paper, we study \emph{learning-augmented non-clairvoyant scheduling} on a single unit-speed machine~\citep{jager2025competitive}: all $n$ jobs are available at time zero, and each job~$j$ has a known weight $w_j>0$ and an unknown processing requirement $p_j>0$ that is revealed only upon completion. A model trained on historical workloads supplies an estimate $\pi_j\ge0$ of $p_j$, which the scheduler uses to allocate \emph{service} across jobs.

The scheduler may share machine capacity across jobs and preempt without loss; we call the resulting trajectory of service allocations an \emph{execution} $S$. We measure scheduling cost by the total weighted completion time,
\begin{equation}
  C(S)=\sum_{j=1}^n w_j C_j(S),
\end{equation}
where $C_j(S)$ denotes the completion time of job~$j$, and compare $C(S)$ against the \emph{offline optimum} $\OPTW(p,w)$ achievable when all processing requirements are known in advance. Under the standard learning-augmented framework~\citep{purohit2018improving,wei2020optimal}, \emph{consistency} bounds the ratio $C(S)/\OPTW(p,w)$ when predictions are exact, whereas \emph{robustness} bounds the same ratio under arbitrary predictions.

Achieving both strong consistency and robustness is challenging because a single underestimated job can stall an entire workload. Consider a scheduler that grants exclusive priority to a job predicted to finish soon, expecting other jobs to wait only briefly. If the job remains unfinished after receiving its predicted service, the scheduler learns that the estimate was too low---yet still cannot observe how much work remains. Should the scheduler keep serving the job to completion, or repeatedly renew its priority based on updated forecasts, each seemingly brief extension can accumulate into a severe delay across all waiting jobs, far outweighing the benefit of finishing one job early.

To guard against such failures, learning-augmented schedulers restrict how predictions can influence service allocations, and most prior work analyzes consistency and robustness one scheduling rule at a time~\citep{purohit2018improving,benomar2025progress}. A single algorithm, however, often bundles multiple safeguards together, for instance, capping both the duration of each exclusive priority grant and how often the same job may regain priority. Proving a worst-case guarantee for the combined rule leaves unclear what each restriction contributes and ties safety to that specific rule's mechanics. We therefore ask a more structural question: which observable restrictions on service suffice to control cost under arbitrary predictions, and which additional restrictions strictly improve robustness without sacrificing the gains achievable under accurate predictions?

To answer this question, \textbf{we shift our analysis from individual scheduling rules to entire classes of executions.} On a fixed instance, predictions affect scheduling cost solely through the service allocations they induce. We therefore evaluate the best and worst costs over all executions satisfying the same observable restrictions on service, including executions that a particular rule may never produce. Every rule enforcing those restrictions inherits the resulting robustness guarantee automatically, regardless of how its ML predictions are trained, revised online, or combined with randomness. Holding these baseline restrictions fixed and comparing nested subclasses, such as allowing repeated priority grants versus restricting each job to at most one, then isolates whether an additional structural constraint strictly improves worst-case robustness while preserving the minimum cost on every instance.

\subsection{Our Structural Perspective}
\label{sec:intro-envelope}

To design an observable restriction that prevents unbounded priority renewals, note that serving one job exclusively for a long interval or renewing its priority back-to-back delays all other jobs identically: capping each grant in isolation cannot stop a chain of renewals. We therefore track each job's cumulative service across all decisions, so updating a prediction never resets its accumulated lead.

Let $e_j(t)$ denote the cumulative service job~$j$ has received by time $t$, which is observable online even though the remaining work is unknown. To account for job weights, we measure progress by \emph{normalized service} $h_j(t)=e_j(t)/w_j$ and define the \emph{floor} $f(t)$ as the smallest normalized service among unfinished jobs. We introduce the \emph{service envelope} to limit how far any job can advance ahead of this floor: for a fixed multiplier $\beta\ge1$, it requires
\begin{equation}
  h_j(t)\le\beta f(t)\qquad\text{whenever job $j$ receives service.}
\end{equation}
A larger $\beta$ grants wider latitude to favor a predicted-short job, while for a fixed $\beta$ the boundary rises only as the floor rises.

Enforcing this condition online uses only weights, cumulative service, and completion events, and accommodates diverse prediction-guided mechanisms---from rules that continuously adjust job rates using updated forecasts to rules that grant a single job temporary exclusive service until it finishes or hits the envelope boundary. Because the envelope alone permits arbitrary idle time, we also require executions to be \emph{non-idling} (using full machine capacity whenever jobs remain), and write $\mathcal E_\beta(p,w)$ for the class of all non-idling executions respecting the envelope.

When an unfinished job reaches $\beta f(t)$ while another job sits at the floor, continuing to serve the leading job alone would violate the envelope. The restriction therefore stops inaccurate predictions from prolonging exclusive service indefinitely, yet the same boundary can also interrupt a job just before completion even when its prediction is exact. \textbf{Our central problem is to determine the best and worst costs permitted by the service envelope and non-idling.} For each fixed instance $(p,w)$ and each $\beta\ge1$, we evaluate
\begin{equation}
  \min_{S\in\mathcal E_\beta(p,w)} C(S)
  \qquad\text{and}\qquad
  \sup_{S\in\mathcal E_\beta(p,w)} C(S).
  \label{eq:intro-question}
\end{equation}
These two benchmarks play asymmetric roles. The minimum sets an instance-wise lower bound on the cost of \emph{any} rule confined to $\mathcal E_\beta$, even under perfect predictions (certifying a rule's \emph{consistency} additionally requires analyzing the specific execution it selects when predictions are exact). The supremum gives the tightest upper bound covering every execution in the class; comparing it with $\OPTW(p,w)$ across all instances yields a uniform \emph{robustness} guarantee inherited automatically by every rule enforcing the envelope.

\subsection{Main Results and Contributions}
\label{sec:contributions}

We characterize the minimum and supremum cost on every weighted instance for $\mathcal E_\beta$ and determine how two nested subclasses affect the instance-wise minimum and the uniform worst-case ratio. We connect these structural bounds to prediction-guided rules and test their empirical implications on production computing traces.

\paragraph{1. Exact cost bounds for the entire service-envelope class.}
We determine both quantities in~\eqref{eq:intro-question} on every weighted instance~(Theorem~\ref{thm:envelope}). Let $D=\sum_j w_jp_j$ be the jobs' own processing cost. Under the envelope, every job must receive some service before the first job can finish, yielding
\[
  \min_{S\in\mathcal E_\beta(p,w)} C(S)
  =\OPTW(p,w)+\frac{\OPTW(p,w)-D}{\beta}.
\]
Even with perfect predictions, the least possible excess over $\OPTW(p,w)$ is therefore $1/\beta$ of the optimal total weighted waiting time.

At the other extreme, delaying one job on a non-idling machine requires serving others, which may cause them to finish early. Yet \emph{a single execution can bring all jobs arbitrarily close to their individual latest completion times simultaneously}~(Lemma~\ref{lem:instance-sharp}). Writing $s_j=p_j/w_j$ for the normalized size of job~$j$, we obtain
\begin{equation}
  \underbrace{\sup_{S\in\mathcal E_\beta(p,w)}\sum_i w_i C_i(S)}_{\text{one execution for all jobs}}
  =
  \underbrace{\sum_i w_i\sup_{S\in\mathcal E_\beta(p,w)} C_i(S)}_{\text{each job considered separately}}
  =\sum_{i,j}w_iw_j\min\{s_j,\beta s_i\}.
  \label{eq:intro-class}
\end{equation}
By the time job~$i$ finishes, job~$j$ can receive at most $w_j\min\{s_j,\beta s_i\}$ units of service. For $\beta>1$, reserving a small fraction of each later job's work lets it delay earlier jobs without finishing prematurely. We further characterize exactly when the supremum is attained. For each normalized size $x$ in the instance, the interval $(x,\beta x]$ must contain either all larger normalized sizes or none of them, and this condition is also sufficient~(Proposition~\ref{prop:envelope-attainment}).

Comparing~\eqref{eq:intro-class} with $\OPTW(p,w)$ across all finite weighted instances via an integral representation yields the sharp uniform robustness guarantee~(Theorem~\ref{thm:uniform-robustness}):
\[
  \sup_{n,p,w}\ \sup_{S\in\mathcal E_\beta(p,w)}
  \frac{C(S)}{\OPTW(p,w)}
  =2\sqrt{\beta}.
\]
Every non-idling rule enforcing the envelope is therefore $2\sqrt{\beta}$-robust regardless of how its predictions are trained or revised, and no smaller factor holds even with unit weights. Complementarily, letting the number of identical jobs grow shows that no non-idling rule confined to $\mathcal E_\beta$ can achieve consistency below $1+1/\beta$, a threshold attainable with static predictions~(Section~\ref{sec:single-signal-guarantees}).

\paragraph{2. Improving robustness while preserving the best achievable consistency.}
The service envelope restricts \emph{how far} a job can advance relative to the floor. Holding $\beta$ fixed, we study \emph{how often} a job can regain priority by comparing two nested classes of \emph{floor-boost schedules}, which share capacity at the floor proportionally to weights and may temporarily grant one job exclusive service (a \emph{boost}), differing only in whether a job may receive more than one boost.

One boost per job suffices to attain the minimum cost on every weighted instance~(Proposition~\ref{prop:envelope-min}), whereas repeated boosts allow a single job to delay successive groups and drive the cost ratio arbitrarily close to $2\sqrt{\beta}$~(Section~\ref{sec:floor-boost-sharpness}). Limiting each job to at most one boost preserves the minimum cost on every instance (and the $1+1/\beta$ consistency limit) while strictly lowering the uniform worst-case ratio~(Theorem~\ref{thm:single-sharp} and Proposition~\ref{prop:one-scale}):
\[
  R_{\rm one}(\beta)<2\sqrt{\beta}\qquad\text{for every }\beta>1,
\]
with the exact closed form $R_{\rm one}(\beta)=2\sqrt{\beta}-2+2/\sqrt{\beta}$ for $\sqrt{\beta}\ge 2+\sqrt3$~(Corollary~\ref{cor:single-closed-form}). Comparing nested subclasses inside $\mathcal E_\beta$ thus isolates the exact structural cost of allowing repeated priority grants.

\paragraph{3. Execution structure explains the exact robustness gap between causal rules.}
We show that this class-level separation carries over verbatim to prediction-guided rules enforcing the same envelope $\beta=1/(\alpha\rho)>1$ ($\alpha,\rho\in(0,1]$). Our weighted extension of the single-signal rule of \citet{benomar2025progress} lies in the one-boost class and saturates $R_{\rm one}(\beta)$ even on unit-weight instances~(Proposition~\ref{prop:one-scale}). Conversely, a minimal deferred-activation rule that lets pending signals reactivate upon returning to the floor lies in the repeated-boost class and saturates $2\sqrt{\beta}$~(Corollary~\ref{cor:multiple-signals}), while relaxing either the cutoff or the floor-return condition yields an unbounded ratio~(Proposition~\ref{prop:unsafe}).

For the original unit-weight single-signal algorithm, our analysis sharpens the prior bound of $1+\beta$ to an exact ratio asymptotic to $2\sqrt{\beta}$ as $\beta\to\infty$, resolving the open question of \citet[Appendix~A.4]{benomar2025progress} without modifying the algorithm. Under accurate guidance (exact predictions for single-signal; truthful first signals at $\alpha p_j$ for deferred activation), both rules incur \emph{the exact same cost on every weighted instance}, achieving $(1+\alpha)$-consistency and attaining the envelope minimum when $\rho=1$~(Corollary~\ref{cor:single} and Proposition~\ref{prop:deferred-first-signal-consistency}).

\paragraph{4. Empirical findings on production traces.}
We evaluate these execution structures on $174$ batches from Alibaba PAI~\citep{weng2022mlaas} and $1{,}411$ batches from Google Borg~\citep{wilkes2011google,reiss2011google} with fixed CatBoost duration predictions. Enforcing the $\beta=4$ cutoff protects against severe tail losses on PAI (lowering the mean ratio from $2.148$ to $1.738$ and the 95th percentile from $4.973$ to $2.191$), whereas removing the cutoff lowers the mean on Borg ($1.813$ to $1.507$) only while predictions remain aligned with jobs---permuting predictions drives the uncapped mean to $3.252$ on Borg and $3.401$ on PAI. Under the same $\beta=4$ envelope, allowing a second boost without new predictions lowers both mean and tail cost on both traces ($1.738\to 1.693$ on PAI; $1.813\to 1.708$ on Borg), showing that a stronger worst-case structural guarantee need not yield lower average cost. Finally, controlled signed-error tests at fixed $\beta=4$ reveal a sharp underestimation cliff at $\rho=1$ (a $1\%$ underestimate raises the mean from $1.218$ to $2.388$ on PAI and $2.382$ on Borg), which a modest cutoff buffer ($\rho=0.95$) eliminates ($1.225$ on both traces) at negligible cost under exact predictions ($1.216\to 1.227$).

\subsection{Related Work}
\label{sec:intro-contributions}

Our work connects three lines of research on non-clairvoyant scheduling: how schedulers incorporate predictions into service allocation, how optimal consistency--robustness trade-offs are characterized, and how limits on relative service control worst-case delay.

\paragraph{Prediction-guided scheduling.}
One family of rules reserves a fraction of machine capacity for a prediction-free baseline: Preferential Round-Robin devotes part of its capacity to serving jobs in predicted processing-time order while sharing the remainder equally~\citep{purohit2018improving}, and \citet{lindermayr2022permutation} extend this approach to direct permutation predictions (targeting Smith's order of nondecreasing $p_j/w_j$ in the weighted setting).

A second family grants a job temporary exclusive service. In the single-signal rule of \citet{benomar2025progress}, the maximum boost duration is proportional to the service attained upon signaling; for unit weights and matching tie conventions, our weighted rule reduces to theirs. They prove $(1+\alpha)$-consistency and $(1+1/(\alpha\rho))$-robustness, leaving open whether this bound can be tightened without altering the algorithm even when $\rho=1$~\citep[Appendix~A.4]{benomar2025progress}---a question our structural analysis resolves. For multiple signals, \citet{benomar2025progress} use delays on randomly sampled job pairs to select between Round Robin and acting on a single common signal index $k$; by contrast, our deferred-activation rule allows multiple activations per job under the same service envelope, isolating the pure effect of the one-boost restriction.

\paragraph{Optimal consistency--robustness trade-offs.}
The minimax literature fixes a consistency target and seeks the smallest worst-case ratio among all rules meeting it. For deterministic rules with static predictions and unit weights, \citet{wei2020optimal} establish an $n$-dependent lower bound, while concurrent work obtains near-optimal bounds for fixed job counts~\citep{li2026nearoptimal} and the exact uniform frontier across all job counts~\citep{benomar2026pareto} (characterizing robustness via a time-wise cost accumulation condition that extends to weighted objectives). Whereas these results pin down the best achievable algorithmic frontier, we characterize the exact best- and worst-case costs implied by observable execution structures---and show that the tightest feasible envelope $\beta=1/\alpha$ already matches the optimal $\Theta(\alpha^{-1/2})$ scaling.

\paragraph{Limits on relative service.}
Several algorithms implicitly restrict how far one job can advance relative to others. For unit weights, Prediction-Drift Round Robin (PDRR) prioritizes the first unfinished job in a predicted order while keeping its service within $1/\varepsilon$ times the common level of all other unfinished jobs~\citep[Lemma~4]{anonymous2026ordinal}; a correct order incurs $\OPTW(p,w)+\varepsilon(\OPTW(p,w)-D)$~\citep[Theorem~7]{anonymous2026ordinal}, and pairwise delay bounds yield $2/\sqrt{\varepsilon}$-robustness~\citep[Lemmas~9 and~11, Proposition~12]{anonymous2026ordinal}, which a PDRR-specific refinement sharpens to $\min\{2/\sqrt{\varepsilon},2+1/\sqrt{\varepsilon}\}$~\citep[Theorem~14]{anonymous2026ordinal}. Without predictions, the deterministic $b$-scaling algorithm of \citet{jager2026lossy} serves weighted jobs in geometric rounds whose normalized service target multiplies by $b>1$ per round, yielding a tight competitive ratio of $2\sqrt{b}$ under lossless preemption~\citep[Theorems~9 and~10]{jager2026lossy}. In a stochastic signal model, \citet[Theorems~1.2 and~A.1]{stochastic2026} similarly derive competitive guarantees from expected pairwise delay bounds, though summing separate pairwise bounds on a fixed instance can in general overestimate worst-case cost when pairs require incompatible allocations.

Our \emph{service envelope} unifies the common restriction underlying PDRR ($\beta=1/\varepsilon$) and lossless $b$-scaling ($\beta=b$) into the full non-idling class $\mathcal E_\beta(p,w)$, allowing multiple jobs to advance concurrently without imposing a round structure. We show that PDRR's cost under a correct order is in fact the exact class minimum (generalized to arbitrary positive weights), and prove that on every fixed weighted instance a single execution can simultaneously approach all pairwise service bounds to arbitrary accuracy---making their weighted sum the exact supremum over $\mathcal E_\beta(p,w)$~(Theorem~\ref{thm:envelope}).

\subsection{Organization}
Section~\ref{sec:model} formalizes the scheduling model, the service envelope, the nested floor-boost execution classes, and the weighted single-signal rule. Section~\ref{sec:packing} establishes the exact fixed-instance cost bounds and the sharp $2\sqrt{\beta}$ uniform robustness ratio for the service envelope and repeated-boost schedules. Section~\ref{sec:consequences} proves the strict robustness improvement of the one-boost class, characterizes its exact ratio $R_{\rm one}(\beta)$, and establishes matching consistency and sharpness results for the single-signal, deferred-activation, and relaxed rules. Section~\ref{app:experiments} presents our synthetic and trace-driven experiments on Alibaba PAI and Google Borg, and Section~\ref{sec:conclusion} concludes. Complete proofs and experimental details appear in Appendices~\ref{app:packing-proofs}--\ref{app:learning-details}.

\section{Learning-Augmented Scheduling and Execution Structure}
\label{sec:model}

This section establishes the structural framework that translates learning-augmented non-clairvoyant scheduling from the analysis of individual algorithms to the analysis of nested execution classes. Section~\ref{sec:problem-setting} formalizes the single-machine weighted scheduling model, prediction inputs, and the consistency and robustness criteria. Section~\ref{sec:execution-structure} introduces the \emph{service envelope} $\mathcal E_\beta$, an observable, predictor-agnostic restriction on relative progress that accommodates diverse scheduling mechanisms—illustrated by a continuous rate-based rule—and links any rule's consistency and robustness to the two extremes of its execution class. Section~\ref{sec:floor-boost-structure} carves out two nested subclasses of floor-boost schedules inside $\mathcal E_\beta$ that differ only in whether a job may regain exclusive priority repeatedly ($\mathcal F_{\beta-1}$) or at most once ($\mathcal F_{\beta-1}^{(1)}$). Finally, Section~\ref{sec:floor-boost-algorithm} anchors this hierarchy in a concrete prediction-guided rule, showing that our weighted extension of the single-signal rule always produces executions in the smaller class $\mathcal F_{\beta-1}^{(1)}$.

\subsection{Scheduling Model, Predictions, and Performance Criteria}
\label{sec:problem-setting}
\label{sec:performance-criteria}

All $n\ge1$ jobs in $J=[n]$ are available at time zero on a single unit-speed machine. The scheduler knows each job's weight $w_j>0$ and learns its processing requirement $p_j>0$ only at completion. A \emph{feasible execution} $S$ assigns measurable processing rates $r_j(t)\ge0$ ($t\ge0$) with $\sum_j r_j(t)\le1$; the machine may share capacity across jobs, and preemption is lossless. We write $e_j(t)$ for cumulative service, $C_j$ for completion time, and $U(t)$ for the set of unfinished jobs:
\[
  e_j(t)=\int_0^t r_j(u)\,du,\qquad
  C_j=\inf\{t\ge0:e_j(t)\ge p_j\},\qquad
  U(t)=\{j:C_j>t\}.
\]
Completed jobs receive zero rate ($r_j(t)=0$ for $t\ge C_j$). An execution is \emph{non-idling} if $\sum_j r_j(t)=1$ at almost every time with $U(t)\ne\varnothing$.

Each unfinished job contributes its weight to the cost per unit of time, so the total weighted completion time is
\begin{equation}
  C(S)=\sum_j w_j C_j=\int_0^\infty A(t)\,dt,
  \qquad A(t)=\sum_{j\in U(t)}w_j .
  \label{eq:alive-weight-identity}
\end{equation}
When the true requirements are known in advance, Smith's rule attains the offline optimum $\OPTW(p,w)$ by serving jobs sequentially in nondecreasing order of normalized size $s_j=p_j/w_j$~\citep{smith1956various}.

In the static prediction model, a predictor supplies processing-time estimates $\pi\in\mathbb R_{\ge0}^n$ before processing begins. A deterministic causal rule $\mathcal A$ chooses rates using only the weights, these estimates, and the service and completion history available at the time of each decision, without observing the remaining work of any unfinished job. For a fixed instance $(p,w)$, each prediction vector $\pi$ induces an execution $S_{\mathcal A}(p,w,\pi)$ with cost
\[
  \ALG_w^{\mathcal A}(p,w,\pi)=C\bigl(S_{\mathcal A}(p,w,\pi)\bigr).
\]

Most work on learning-augmented scheduling evaluates an individual scheduling rule $\mathcal A$ through two complementary worst-case criteria~\citep{purohit2018improving,wei2020optimal}. For $\gamma,R\ge1$, a rule $\mathcal A$ is \emph{$\gamma$-consistent} and \emph{$R$-robust} if, with the same parameter settings across all finite job counts $n\ge1$, processing requirements $p\in\mathbb R_{>0}^n$, and weights $w\in\mathbb R_{>0}^n$,
\[
\begin{aligned}
  &\ALG_w^{\mathcal A}(p,w,p)\le\gamma\,\OPTW(p,w)
    &&\text{(consistency),}\\
  &\ALG_w^{\mathcal A}(p,w,\pi)\le R\,\OPTW(p,w)
    \quad\text{for all }\pi\in\mathbb R_{\ge0}^n
    &&\text{(robustness).}
\end{aligned}
\]
We omit the superscript when the rule is clear. Here, \emph{consistency} measures how closely $\mathcal A$ approaches the offline optimum when predictions are exact ($\pi=p$): $\gamma=1$ corresponds to offline optimality, while $\gamma-1$ quantifies the overhead paid to guard against potential errors. By contrast, \emph{robustness} provides a worst-case safety guarantee under arbitrary—possibly adversarial or arbitrarily inaccurate—predictions, ensuring that poor forecasts cannot cause unbounded delays.

In this standard rule-by-rule evaluation, both guarantees are tied to the specific mechanics of a single algorithm $\mathcal A$. From an execution perspective, however, the two criteria play asymmetric roles: consistency depends on the \emph{specific} execution $\mathcal A$ selects under accurate guidance, whereas robustness must hold simultaneously across \emph{every} execution $\mathcal A$ can generate as predictions vary (and, more generally, pathwise across every execution $S$ induced by online revised predictions, repeated signals as in Section~\ref{sec:multiple-signals}, or internal randomness). Because scheduling cost depends on predictions solely through the execution they induce, lifting the analysis from an individual rule to an entire class of executions lets us certify robustness uniformly for all rules sharing the same structural restrictions—a perspective we formalize next.

\subsection{The Service Envelope and Its Execution Class}
\label{sec:execution-structure}

We now formalize the service envelope introduced in Section~\ref{sec:intro-envelope}. Recall that each job's progress is measured by its normalized service $h_j(t)=e_j(t)/w_j$. While jobs remain unfinished, define the floor and the set of jobs at the floor by
\[
  f(t)=\min_{i\in U(t)}h_i(t),\qquad
  F(t)=\{i\in U(t):h_i(t)=f(t)\}.
\]
Both quantities are directly observable online. Because service is nondecreasing and no new jobs arrive, $f(t)$ never decreases.

\begin{definition}[Service envelope]
\label{def:envelope}
For $\beta\ge1$, let $\mathcal E_\beta(p,w)$ be the class of feasible non-idling executions satisfying, for almost every time $t$ with jobs remaining,
\begin{equation}
  r_j(t)>0 \quad\Longrightarrow\quad h_j(t)\le\beta f(t)
  \qquad\text{for every }j.
  \label{eq:service-envelope}
\end{equation}
\end{definition}

When $\beta=1$, only jobs at the floor may receive service; larger values of $\beta$ grant wider latitude to prioritize preferred jobs relative to the least-served unfinished job. Crucially, enforcing~\eqref{eq:service-envelope} online requires only observable quantities—weights, cumulative service, and completion events—with no knowledge of the true sizes $p$. Membership in $\mathcal E_\beta(p,w)$ therefore depends solely on the resulting service allocations, regardless of how predictions are generated or revised. When analyzing the performance limits of $\mathcal E_\beta(p,w)$ itself, however, we may use the true sizes $p$ to construct feasible executions that pin down its exact extremes.

\paragraph{Example: a continuous rate-based rule.}
As a simple illustration, suppose that at each time $t$ with $U(t)\ne\varnothing$, a scheduler assigns every unfinished job $j\in U(t)$ a measurable multiplier $a_j(t)\in[1,\beta]$ (for instance, assigning $\beta$ to a prediction-preferred job and $1$ to all others) and sets
\[
  r_j(t)=\frac{w_j a_j(t)}{Z(t)},
  \qquad Z(t)=\sum_{k\in U(t)} w_k a_k(t).
\]
This execution is non-idling, and for any two jobs $i,j\in U(t)$, since both are unfinished throughout $[0,t]$ and $1\le a_i(u),a_j(u)\le\beta$,
\[
  h_j(t)=\int_0^t \frac{a_j(u)}{Z(u)}\,du
  \le \beta\int_0^t \frac{1}{Z(u)}\,du
  \le \beta\int_0^t \frac{a_i(u)}{Z(u)}\,du
  =\beta h_i(t).
\]
Taking the minimum over $i\in U(t)$ gives $h_j(t)\le\beta f(t)$, so the execution belongs to $\mathcal E_\beta(p,w)$ regardless of how the multipliers $a_j(t)$ are chosen or updated over time.

\paragraph{From rule-level guarantees to class-level bounds.}
This abstraction traps any rule's consistency and robustness between the two extremes of the execution class it inhabits, decoupling worst-case guarantees from how predictions are produced or updated. Formally, fix $(p,w)$ and suppose a rule $\mathcal A$ satisfies $S_{\mathcal A}(p,w,\pi)\in\mathcal E_\beta(p,w)$ for every prediction vector $\pi\in\mathbb R_{\ge0}^n$. Then
\[
  \inf_{S\in\mathcal E_\beta(p,w)} C(S)
  \le \ALG_w^{\mathcal A}(p,w,p)
  \le \sup_{\pi}\ALG_w^{\mathcal A}(p,w,\pi)
  \le \sup_{S\in\mathcal E_\beta(p,w)} C(S).
\]
The two endpoints serve asymmetric roles: the lower endpoint sets an instance-wise floor on how well \emph{any} rule in $\mathcal E_\beta$ can perform even with perfect predictions (while certifying consistency additionally requires analyzing the specific execution chosen at $\pi=p$), whereas the upper endpoint yields a worst-case robustness bound automatically inherited by every rule—static, online, or randomized—whose executions remain in $\mathcal E_\beta(p,w)$.

Moreover, an individual rule may satisfy additional structural restrictions beyond~\eqref{eq:service-envelope} that exclude high-cost executions while preserving low-cost ones. Comparing nested execution classes therefore isolates the exact effect of each restriction on consistency and robustness.

\subsection{Floor-Boost Execution Classes}
\label{sec:floor-boost-structure}

The service envelope $\mathcal E_\beta(p,w)$ restricts \emph{how far} any job may advance relative to the floor, but leaves open both \emph{how} priority is granted and \emph{how often} a job may move ahead once the others catch up. Within $\mathcal E_\beta(p,w)$, we now introduce two nested subclasses of \emph{floor-boost schedules}---a general class allowing repeated priority intervals and a stricter \emph{one-boost} subclass---which serve two roles in the remainder of the paper. First, in Section~\ref{sec:packing}, the general floor-boost class provides a clean discrete structure that already attains the exact worst-case cost ratio of the full envelope $\mathcal E_\beta$. Second, in Section~\ref{sec:consequences}, holding $\beta$ fixed and comparing these two nested subclasses isolates the structural effect of limiting \emph{how often} a job can regain priority, showing that restricting each job to at most one boost yields a strictly tighter worst-case guarantee without giving up the envelope's best-case performance.

Unlike rate-sharing rules that divide machine capacity continuously across unfinished jobs, a floor-boost schedule interrupts regular service to grant a single job temporary exclusive use of the machine; we call such an interval a \emph{boost}. Between boosts, both subclasses run Weighted Shortest Elapsed Time First (WSETF)~\citep{kim2003weighted}, which assigns rate $w_j/\sum_{i\in F(t)}w_i$ to every $j\in F(t)$ and zero to all other jobs, so all jobs at the floor advance at the same normalized rate. Both classes impose the same rules on when a boost may start and how long it may last; they differ only in whether a job can receive more than one boost.

\begin{definition}[Floor-boost schedules]
\label{def:floor-boost-schedule}
Fix $c\ge0$. A \emph{boost} $b$ is an interval $[t_b,t_b+L_b)$ of length $L_b>0$ during which a single job $j(b)$ receives the full machine capacity. A feasible non-idling execution is a \emph{$c$-floor-boost schedule} if it admits a possibly empty collection of pairwise disjoint boosts satisfying the following conditions:
\begin{enumerate}
  \item \emph{Regular service.} Outside the boost intervals, the scheduler follows WSETF at almost every time when jobs remain unfinished.

  \item \emph{Activation at the floor.} At the start of each boost $b$, the selected job $j=j(b)$ is unfinished and lies at the floor:
  \begin{equation}
    j\in U(t_b), \qquad h_j(t_b)=f(t_b).
    \label{eq:boost-floor}
  \end{equation}

  \item \emph{Duration limit.} At unit speed, boost $b$ delivers $L_b$ additional units of service to job $j=j(b)$, at most $c$ times its attained service at activation:
  \begin{equation}
    L_b\le c\,e_j(t_b).
    \label{eq:boost-length}
  \end{equation}
\end{enumerate}
We write $\mathcal F_c(p,w)$ for the class of all such executions, with no prescribed limit on the number of boosts per job, and $\mathcal F_c^{(1)}(p,w)$ for the subclass admitting such a collection with at most one boost per job.
\end{definition}

Although a boost grants one job exclusive use of the machine, the floor-activation and duration conditions together keep its lead within a fixed service envelope, regardless of how many boosts occur.

\begin{lemma}[Envelope membership of floor-boost schedules]
\label{lem:floor-boost-envelope}
For every instance $(p,w)$ and every $c\ge0$, every $c$-floor-boost schedule satisfies the service envelope with $\beta=1+c$, regardless of how often a job receives a boost. Thus
\[
  \mathcal F_c^{(1)}(p,w)
  \subseteq \mathcal F_c(p,w)
  \subseteq \mathcal E_{1+c}(p,w).
\]
\end{lemma}

\begin{proof}
The first inclusion is immediate from Definition~\ref{def:floor-boost-schedule}. For the second, fix an execution in $\mathcal F_c(p,w)$. During regular service, WSETF serves only jobs at the floor ($h_j(t)=f(t)\le(1+c)f(t)$), so~\eqref{eq:service-envelope} holds with $\beta=1+c$. For any boost $b$ of job $j=j(b)$, activation at the floor~\eqref{eq:boost-floor} gives $h_j(t_b)=f(t_b)$, and dividing the duration limit~\eqref{eq:boost-length} by $w_j$ bounds the increase in normalized service:
\[
  \frac{L_b}{w_j}\le c\,h_j(t_b)=c\,f(t_b).
\]
Since job~$j$ runs at unit rate, for every $t\in[t_b,t_b+L_b)$,
\[
  h_j(t)=f(t_b)+\frac{t-t_b}{w_j}
  \le f(t_b)+\frac{L_b}{w_j}
  \le (1+c)f(t_b)
  \le (1+c)f(t),
\]
where the last inequality uses the monotonicity of the floor $f$. Because this bound depends only on the service level at activation, it holds identically for repeated boosts of the same job.
\end{proof}

Setting $c=\beta-1$ places the nested hierarchy $\mathcal F_{\beta-1}^{(1)}\subseteq\mathcal F_{\beta-1}\subseteq\mathcal E_\beta$ inside the same service envelope. Section~\ref{sec:packing} shows that $\mathcal F_{\beta-1}$ has the same sharp uniform ratio $2\sqrt{\beta}$ as $\mathcal E_\beta$, whereas Section~\ref{sec:single-sharp} proves that $\mathcal F_{\beta-1}^{(1)}$ strictly lowers this bound for every $\beta>1$ while still attaining the envelope's instance-wise minimum. We next exhibit a concrete prediction-guided rule whose executions always lie in $\mathcal F_{\beta-1}^{(1)}$.

\subsection{The Weighted Single-Signal Rule}
\label{sec:floor-boost-algorithm}
\label{sec:single-signal-starting-point}

The preceding subsection specifies when a boost may start and how long it may last. We now show how a scheduler can use processing-time predictions to make both decisions. We extend the single-signal rule of \citet{benomar2025progress} to arbitrary positive weights by using WSETF for regular service. Every execution of this rule belongs to the one-boost class.
Fix $\alpha,\rho\in(0,1]$. Each positive prediction $\pi_j$ sets two thresholds on the cumulative service of job~$j$. The scheduler runs WSETF until a job completes or signals. Job~$j$ signals once if it is still unfinished when its service reaches the \emph{checkpoint} $\alpha\pi_j$. When the scheduler acts on the signal, it serves $j$ alone until the job completes or its cumulative service reaches the \emph{cutoff} $\pi_j/\rho$, whichever comes first. A job with $\pi_j=0$ never signals.

Algorithm~\ref{alg:weighted-single-signal} maintains the set $U$ of unfinished jobs and the subset $V$ of jobs that can still signal. At each event, the scheduler removes completed jobs before collecting signals. A job that finishes at its checkpoint therefore receives no boost. The scheduler places simultaneous signals in a queue $B$ and processes them in a fixed order before resuming WSETF. A job that remains unfinished above the floor waits until the floor catches up.

\begin{algorithm}[!htbp]
\caption{Weighted single-signal rule}
\label{alg:weighted-single-signal}
\small
\begin{algorithmic}[1]
  \Require Weights $w$, predictions $\pi$, parameters $\alpha,\rho$, and a fixed job order
  \State $U\gets J$, $V\gets\{j\in J:\pi_j>0\}$, and $e_j\gets0$ for all $j$
  \While{$U\ne\varnothing$}
    \State Run WSETF until a job completes or some $j\in V$ reaches $e_j=\alpha\pi_j$
    \State Remove all completed jobs from $U$
    \State $B\gets\{j\in U\cap V:e_j=\alpha\pi_j\}$, in the fixed job order
    \State $V\gets(V\cap U)\setminus B$
    \For{each $j$ in $B$ in order}
      \If{$e_j<\pi_j/\rho$}
        \State Serve $j$ alone until it completes or $e_j=\pi_j/\rho$
      \EndIf
      \State Remove $j$ from $U$ if it has completed
    \EndFor
  \EndWhile
\end{algorithmic}
\end{algorithm}

\begin{proposition}[Membership in the one-boost class]
\label{prop:membership}
Let $\mathcal A$ be Algorithm~\ref{alg:weighted-single-signal} and set $\beta=1/(\alpha\rho)$. For every instance $(p,w)$ and every prediction vector $\pi\ge0$,
\[
  S_{\mathcal A}(p,w,\pi)
  \in\mathcal F_{\beta-1}^{(1)}(p,w)
  \subseteq\mathcal F_{\beta-1}(p,w)
  \subseteq\mathcal E_\beta(p,w).
\]
\end{proposition}

\begin{proof}
The scheduler runs WSETF outside boosts and processes boosts one at a time. Both modes use the full machine capacity while jobs remain. A job leaves $V$ when it signals and never reenters, so each job receives at most one boost. There are at most $n$ signals and $n$ completions. Between these events, each unfinished job can join the floor at most once under WSETF, so the rates change only finitely many times. It remains to verify the activation and duration conditions in Definition~\ref{def:floor-boost-schedule}.

Consider a job~$j$ that signals at time $\tau_j$ and starts a positive-duration boost at time $t_b$. Since only jobs that have already signaled can receive service during a boost, job~$j$ reaches its checkpoint under WSETF. Hence $h_j(\tau_j)=f(\tau_j)$. If other jobs signal at the same time, job~$j$ may have to wait. While waiting, it remains unfinished and receives no service. The floor cannot decrease or rise above the unchanged normalized service of job~$j$. Thus
\begin{equation}
  f(\tau_j)\le f(t_b)\le h_j(t_b)=h_j(\tau_j)=f(\tau_j).
  \label{eq:signal-floor-level}
\end{equation}
In particular, $h_j(t_b)=f(t_b)$, so the boost starts at the floor.

The same waiting argument gives $e_j(t_b)=e_j(\tau_j)=\alpha\pi_j$. The cutoff for job~$j$ is therefore $\pi_j/\rho=\beta e_j(t_b)$. Since the job runs at unit rate and may finish before reaching the cutoff, the boost duration satisfies
\begin{equation}
  L_b\le\frac{\pi_j}{\rho}-e_j(t_b)
      =(\beta-1)e_j(t_b).
  \label{eq:single-signal-boost-length}
\end{equation}
When $\beta=1$, the two thresholds coincide and no positive-duration boost occurs. This proves membership in $\mathcal F_{\beta-1}^{(1)}(p,w)$. The remaining inclusions follow from Lemma~\ref{lem:floor-boost-envelope}.
\end{proof}

The prediction determines both thresholds but cancels from their ratio. Changing the predictions can therefore change the execution while leaving the envelope fixed.

\section{Sharp Cost Bounds for the Service Envelope}
\label{sec:packing}

On every fixed instance, we determine the exact minimum and supremum cost over the service envelope $\mathcal E_\beta$ and characterize when the supremum is attained. We then establish the sharp uniform robustness bound of $2\sqrt{\beta}$ across all instances. Fix an instance $(p,w)$ and write $s_i=p_i/w_i$ for the normalized size of job~$i$. Since the machine never idles while jobs remain, $C_i$ equals the total service received by all jobs by the time $i$ finishes. By then, the normalized service of job~$j$ is limited by both its own size $s_j$ and the envelope bound $\beta s_i$. We denote the resulting upper bound on $C_i$ by $B_i$ and the weighted sum of these bounds by $K_\beta$:
\begin{equation}
 B_i=\sum_j w_j\min\{s_j,\beta s_i\},
 \qquad
 K_\beta=\sum_i w_i B_i
 =\sum_{i,j}w_iw_j\min\{s_j,\beta s_i\}.
 \label{eq:kernel}
\end{equation}
Let $D=\sum_i w_i p_i$ denote the cost of the jobs' own processing, and write $I=K_1$, which equals the total weighted completion time of WSETF. We use the true sizes to evaluate these quantities; a scheduler can enforce the envelope using only weights, attained service, and completion events.

Our first theorem determines the minimum cost over $\mathcal E_\beta(p,w)$ and shows that $K_\beta$ is the exact supremum. Although the bounds $B_i$ are derived one job at a time, a single execution can approach all of them simultaneously.

\begin{theorem}[Exact cost bounds on a fixed instance]
\label{thm:envelope}
Fix a finite instance $(p,w)$ with positive processing requirements and weights. For every $\beta\ge1$,
\begin{align}
 \min_{S\in\mathcal E_\beta(p,w)} C(S)
 &=\OPTW(p,w)+\frac{\OPTW(p,w)-D}{\beta},
 \label{eq:envelope-min}\\
 \sup_{S\in\mathcal E_\beta(p,w)} C(S)
 &=\sum_i w_i\sup_{S\in\mathcal E_\beta(p,w)}C_i(S)
 =K_\beta.
 \label{eq:instance-sup}
\end{align}
The minimum is attained in $\mathcal F_{\beta-1}^{(1)}(p,w)$, where each job receives at most one boost.
\end{theorem}

Equation~\eqref{eq:envelope-min} quantifies the unavoidable price of respecting the envelope even with perfect predictions: the least possible excess over the offline optimum is $1/\beta$ times the total weighted waiting time in an optimal schedule. At the other extreme, delaying one job on a non-idling machine requires serving others, which may cause them to finish early. The weighted sum $K_\beta$ of the individual bounds might therefore overestimate the worst possible cost, yet~\eqref{eq:instance-sup} shows that it is exact.

On a fixed instance, the worst-case cost ratio over $\mathcal E_\beta(p,w)$ is thus $K_\beta/\OPTW(p,w)$. To obtain a uniform robustness guarantee, we keep $\beta$ fixed and vary the processing requirements, the weights, and the number of jobs. Our next theorem shows that the tightest factor valid across all instances is $2\sqrt{\beta}$.

\begin{theorem}[Sharp uniform robustness]
\label{thm:uniform-robustness}
For every $\beta\ge1$ and every instance with $n$ jobs,
\begin{equation}
 K_\beta\le\sqrt{\beta}\,\bigl(2\OPTW(p,w)-D\bigr)
 \le\frac{2n}{n+1}\sqrt{\beta}\,\OPTW(p,w).
 \label{eq:floor-boost-refined}
\end{equation}
When the number of jobs is unrestricted,
\begin{equation}
 \sup_{n,p,w}\ \sup_{S\in\mathcal E_\beta(p,w)}
 \frac{C(S)}{\OPTW(p,w)}
 =
 \sup_{n,p,w}\ \sup_{S\in\mathcal F_{\beta-1}(p,w)}
 \frac{C(S)}{\OPTW(p,w)}
 =2\sqrt{\beta}.
 \label{eq:sharp-class}
\end{equation}
Both suprema remain unchanged when all weights are one.
\end{theorem}

\begin{remark}[Consistency--robustness trade-off of $\mathcal E_\beta$]
\label{rem:envelope-tradeoff}
Taken together, Theorems~\ref{thm:envelope} and~\ref{thm:uniform-robustness} pin down the exact trade-off governed by the envelope parameter $\beta$. At $\beta=1$, $\mathcal E_1$ reduces to WSETF, whose best-case and worst-case ratios both approach~$2$ as $n\to\infty$. Increasing $\beta$ lowers the minimum achievable excess over $\OPTW$ in~\eqref{eq:envelope-min} at rate $1/\beta$, while raising the uniform worst-case ratio in~\eqref{eq:sharp-class} at rate $2\sqrt{\beta}$. In particular, because $D/\OPTW$ can be arbitrarily small, any non-idling rule confined to $\mathcal E_\beta$ that achieves $(1+\alpha)$-consistency across all instances must satisfy $\beta\ge 1/\alpha$, whereas every rule in $\mathcal E_\beta$ automatically inherits a $2\sqrt{\beta}$-robustness guarantee regardless of how its predictions are generated or revised.
\end{remark}

\paragraph{Proof overview.}
Section~\ref{sec:completion-accounting} establishes Theorem~\ref{thm:envelope} through two constructions. Both complete jobs in Smith's order, but they differ in how much service the remaining jobs receive before each completion, allowing one construction to attain the minimum and the other to approach the supremum. Sections~\ref{sec:regular-area} and~\ref{sec:floor-boost-sharpness} then prove Theorem~\ref{thm:uniform-robustness} by deriving the square-root upper bound and presenting a matching family of instances with repeated boosts. Full technical verifications for the simultaneous sharpness construction and the asymptotic tightness analysis are deferred to Appendix~\ref{app:packing-proofs}.

\subsection{Exact Cost Bounds on a Fixed Instance}
\label{sec:completion-accounting}

To prove Theorem~\ref{thm:envelope}, we first relate each job's completion time to the service received by the other jobs. By the time job~$i$ finishes, the machine has delivered $C_i$ units of service because it never idles: $p_i$ units went to $i$, and the rest went to other jobs. Consider a job~$j$ that finishes no earlier than $i$. The envelope limits how far $j$ can advance ahead of $i$, giving an upper bound on $h_j(C_i)$, and symmetrically limits how far $i$ can advance ahead of $j$, giving a lower bound on the same quantity. We use the lower bound to determine the minimum cost and the upper bound to determine the supremum.

\begin{lemma}[Service at completion]
\label{lem:service-integral}
For every $S\in\mathcal E_\beta(p,w)$ and all jobs $i,j$,
\begin{equation}
 C_i=\sum_j w_j h_j(C_i),\qquad
 h_j(C_i)\le\min\{s_j,\beta s_i\}.
 \label{eq:completion-service}
\end{equation}
If $C_i\le C_j$, then
\[
 \frac{s_i}{\beta}\le h_j(C_i)\le\min\{s_j,\beta s_i\}.
\]
\end{lemma}

\begin{proof}
\emph{Total service at completion.}
Let $P=\sum_jp_j$ be the total workload. If any job were still unfinished at time $P$, the machine would have been busy throughout $[0,P)$ and would already have processed all $P$ units of work, a contradiction. Hence every job finishes by $P$. Because the machine never idles while job~$i$ is unfinished, we have $\sum_j r_j(v)=1$ for almost every $v\in[0,C_i)$, and integrating over $[0,C_i)$ gives
\[
 C_i=\int_0^{C_i}\sum_j r_j(v)\,dv
 =\sum_j e_j(C_i)=\sum_j w_j h_j(C_i).
\]

\emph{Pairwise envelope bound before completion.}
The envelope constrains job~$j$ only while it receives service, whereas at time $C_i$ job~$j$ may be waiting or already finished. We therefore first show that
\[
 h_j(t)\le\beta h_i(t)\qquad\text{for every }0\le t\le C_i.
\]
Fix such a time $t$. Job~$i$ is unfinished throughout $[0,t)$, so $f(v)\le h_i(v)$ for every $v<t$. Since service never decreases, at almost every $v<t$ with $r_j(v)>0$ we have
\[
 h_j(v)\le\beta f(v)\le\beta h_i(v)\le\beta h_i(t).
\]
Thus $j$ can receive service before $t$ only while its normalized service is at most $\beta h_i(t)$. Suppose for contradiction that $h_j(t)>\beta h_i(t)$. Because $h_j$ is continuous and nondecreasing with $h_j(0)=0$, there exists a time $\tau<t$ such that
\[
 \beta h_i(t)<h_j(\tau)<h_j(t).
\]
By monotonicity of $h_j$, we have $h_j(v)\ge h_j(\tau)>\beta h_i(t)$ for every $v\in(\tau,t)$. By the contrapositive of the preceding inequality, $r_j(v)=0$ almost everywhere on $(\tau,t)$, which gives
\[
 h_j(t)-h_j(\tau)=\frac1{w_j}\int_\tau^t r_j(v)\,dv=0.
\]
This contradicts $h_j(\tau)<h_j(t)$ and establishes $h_j(t)\le\beta h_i(t)$.

\emph{Upper and lower bounds at $C_i$.}
Evaluating at $t=C_i$, where $h_i(C_i)=s_i$, yields $h_j(C_i)\le\beta s_i$. Combining this with $h_j(C_i)\le s_j$ gives $h_j(C_i)\le\min\{s_j,\beta s_i\}$.

If $C_i\le C_j$, then job~$j$ is also unfinished throughout $[0,C_i)$. Exchanging the roles of $i$ and $j$ in the pairwise bound at $t=C_i$ gives
\[
 s_i=h_i(C_i)\le\beta h_j(C_i),
\]
or equivalently $h_j(C_i)\ge s_i/\beta$. The same argument covers simultaneous completions.
\end{proof}

\paragraph{A pairwise decomposition of scheduling cost.}
Lemma~\ref{lem:service-integral} bounds the service that one job can receive before another finishes. To translate these bounds into a bound on total cost, we group the contributions to $C(S)$ by pairs of jobs.
Multiplying the identity for $C_i$ in~\eqref{eq:completion-service} by $w_i$ and summing over $i$ gives a term $w_iw_jh_j(C_i)=w_i e_j(C_i)$ for each ordered pair $(i,j)$, measuring how much the processing of $j$ contributes to $w_iC_i$. The diagonal terms ($i=j$) sum to $D=\sum_i w_ip_i$. Combining the two terms for each unordered pair of distinct jobs gives
\begin{equation}
 C(S)=\sum_{i,j}w_iw_jh_j(C_i)
 =D+\sum_{i<j}w_iw_j\bigl(h_i(C_j)+h_j(C_i)\bigr).
 \label{eq:pairwise-cost-decomposition}
\end{equation}
For a pair with $C_i\le C_j$, job~$i$ has already received all $p_i$ units of processing by time $C_j$, so the pair contributes
\[
 w_jp_i+w_i e_j(C_i)=w_iw_j\bigl(s_i+h_j(C_i)\bigr).
\]
The first term depends on which job finishes first; the second depends on how much service the later job receives before that completion.

The same decomposition applies to the offline optimum. Smith's rule processes jobs one at a time in nondecreasing order of normalized size~\citep{smith1956various}. If Smith's rule places $i$ before $j$, then $s_i\le s_j$ and $h_j(C_i)=0$, so the pair contributes $w_jp_i=w_iw_j\min\{s_i,s_j\}$. Summing over pairs gives
\begin{equation}
 \OPTW(p,w)=D+\sum_{i<j}w_iw_j\min\{s_i,s_j\}
 =\frac{I+D}{2}.
 \label{eq:smith-atoms}
\end{equation}
The last equality follows because $I=K_1$ counts each distinct pair twice and each job's own processing once.

\paragraph{Attaining the minimum.}
Even if an execution finishes jobs in Smith's order, the envelope forces it to give some service to the later job in each pair: whenever $C_i\le C_j$, Lemma~\ref{lem:service-integral} requires $h_j(C_i)\ge s_i/\beta$. We use this requirement to bound the extra cost of each pair and then construct a single schedule that attains all these lower bounds simultaneously.

\begin{proposition}[One boost per job suffices to attain the minimum]
\label{prop:envelope-min}
For every instance $(p,w)$ and every $\beta\ge1$,
\[
 \min_{S\in\mathcal E_\beta(p,w)} C(S)
 =\OPTW(p,w)+\frac{\OPTW(p,w)-D}{\beta}.
\]
A schedule in $\mathcal F_{\beta-1}^{(1)}(p,w)$ attains this minimum.
\end{proposition}

\begin{proof}
\emph{A lower bound for each pair.}
Fix $S\in\mathcal E_\beta(p,w)$ and order the jobs by completion time, breaking ties arbitrarily. Consider any pair in which $i$ precedes $j$ (so $C_i\le C_j$, though $i$ need not have the smaller normalized size). We have $h_i(C_j)=s_i$, and Lemma~\ref{lem:service-integral} gives $h_j(C_i)\ge s_i/\beta$. Since $s_i\ge\min\{s_i,s_j\}$, it follows that
\[
 h_i(C_j)+h_j(C_i)
 =s_i+h_j(C_i)
 \ge (1+1/\beta)s_i
 \ge (1+1/\beta)\min\{s_i,s_j\}.
\]
Multiplying by $w_iw_j$ shows that each pair contributes at least $1+1/\beta$ times its contribution under Smith's rule. By~\eqref{eq:smith-atoms}, these Smith's-rule contributions sum to $\OPTW-D$. Adding the jobs' own processing costs via~\eqref{eq:pairwise-cost-decomposition} gives
\[
 C(S)\ge D+(1+1/\beta)(\OPTW-D)
 =\OPTW+\frac{\OPTW-D}{\beta}.
\]

\emph{Conditions for equality.}
Since $w_iw_j>0$, a strict inequality for even one pair makes the total cost strictly larger than the bound. Equality therefore holds if and only if every pair with $i$ preceding $j$ in completion order satisfies
\[
 s_i\le s_j
 \qquad\text{and}\qquad
 h_j(C_i)=s_i/\beta.
\]
The first condition enforces Smith's order. The second sets a common target for all jobs following $i$: each must reach $s_i/\beta$ by the time $i$ finishes, and none can receive further service between reaching that level and the completion of $i$. Because these targets never decrease in Smith's order, reaching one target never pushes a remaining job past the next.

\emph{Attaining all pairwise bounds simultaneously.}
Index the jobs so that $s_1\le\cdots\le s_n$. Suppose first that $\beta>1$. We construct the schedule inductively over stages $i=1,\ldots,n$, maintaining the invariant that at the start of stage $i$, all surviving jobs $i,\ldots,n$ share a common normalized service level at most $s_i/\beta$. Initially all jobs are at level $0\le s_1/\beta$, so the invariant holds for $i=1$.

In stage $i$, run WSETF to raise the normalized service of jobs $i,\ldots,n$ together until they reach $s_i/\beta$. No job finishes during this phase because $s_i/\beta<s_i\le s_j$ for every $j\ge i$. Next, serve job~$i$ alone until it finishes. It starts at the floor with $w_i s_i/\beta=p_i/\beta$ units of service, so its remaining work is
\[
 p_i-\frac{p_i}{\beta}=(\beta-1)\frac{p_i}{\beta},
\]
exactly the maximum boost length allowed in $\mathcal F_{\beta-1}$. At $C_i$, every job $j>i$ remains at level $s_i/\beta$, achieving equality simultaneously for all pairs $(i,j)$ with $j>i$. If $i<n$, the surviving jobs $i+1,\ldots,n$ now share the common level $s_i/\beta\le s_{i+1}/\beta$ (when $s_i=s_{i+1}$, they are already at the next target and the next boost begins immediately), preserving the invariant for stage $i+1$. Later stages do not alter the values $h_j(C_i)$ already fixed at $C_i$. By induction, the resulting execution attains every pairwise lower bound.

For $\beta=1$, WSETF alone raises all unfinished jobs together; jobs of equal normalized size finish simultaneously, and breaking ties in index order gives $h_j(C_i)=s_i=s_i/\beta$ for every $i<j$, so the same equality conditions hold.

In both cases, each job receives at most one boost. Since $\mathcal F_{\beta-1}^{(1)}\subseteq\mathcal F_{\beta-1}\subseteq\mathcal E_\beta$, all three classes share the same minimum.
\end{proof}

\paragraph{Approaching all completion-time bounds at once.}
We again complete the jobs in Smith's order. In the minimizing execution, each later job~$j$ has normalized service $s_i/\beta$ when job~$i$ finishes. To attain $C_i=B_i$, every term in the sum for $C_i$ must instead reach its upper bound, requiring each later job~$j$ to reach $\min\{s_j,\beta s_i\}$ by time $C_i$.

These targets can conflict: if $s_j\le\beta s_i$, reaching the target would complete $j$ by time $C_i$, and if also $B_j>B_i$, this would force $C_j\le C_i\le B_i<B_j$. We resolve the conflict by scaling down every later job's target by the same small fraction $\varepsilon$, keeping each job unfinished until its turn while approaching all bounds in a single execution.

\begin{lemma}[Simultaneous sharpness on a fixed instance]
\label{lem:instance-sharp}
Let $P=\sum_j p_j$. For every $\varepsilon>0$, there exists a single execution $S_\varepsilon\in\mathcal E_\beta(p,w)$ such that
\[
 0\le B_i-C_i(S_\varepsilon)\le\varepsilon P
 \qquad\text{for every job }i.
\]
\end{lemma}

\begin{proof}[Proof idea]
For $\beta=1$, WSETF already achieves $C_i=B_i$ for every $i$. For $\beta>1$ and $0<\varepsilon\le 1-1/\beta$, index the jobs in Smith's order $s_1\le\cdots\le s_n$ and prescribe the normalized service of job~$j$ at completion $C_i$ as $q_{ij}=s_j$ for $j\le i$ and $q_{ij}=(1-\varepsilon)\min\{s_j,\beta s_i\}$ for $j>i$. Holding back an $\varepsilon$ fraction of each later job's allowance guarantees that no job finishes prematurely while keeping the targets nondecreasing across stages.

In stage $i$, we allocate constant non-idling rates so that every job's normalized service moves linearly from $q_{i-1,j}$ to $q_{ij}$. Because the active targets satisfy $(1-\varepsilon)s_i\le q_{ij}\le\beta(1-\varepsilon)s_i$ for all $j\ge i$, the pairwise envelope inequalities $h_j(t)\le\beta h_k(t)$ hold at the end of every stage (and hence at the start of the next stage, beginning from zero), and therefore throughout each stage by linearity. At completion $C_i$, only the later jobs $j>i$ fall short of their upper bounds, each by an $\varepsilon$ fraction, yielding $0\le B_i-C_i(S_\varepsilon)\le\varepsilon P$ simultaneously for every $i$. The full proof is given in Appendix~\ref{app:instance-sharp}.
\end{proof}

\paragraph{Completing the proof of Theorem~\ref{thm:envelope}.}
Proposition~\ref{prop:envelope-min} proves~\eqref{eq:envelope-min}. Lemma~\ref{lem:instance-sharp} implies $\sup_{S\in\mathcal E_\beta(p,w)}C_i(S)=B_i$ for every job~$i$; crucially, because the same execution $S_\varepsilon$ approximates all $B_i$ at once, we can sum the errors to obtain
\[
 0\le K_\beta-C(S_\varepsilon)
 =\sum_i w_i\bigl(B_i-C_i(S_\varepsilon)\bigr)
 \le\varepsilon P\sum_i w_i.
\]
Since the instance is fixed, the right-hand side tends to zero as $\varepsilon\downarrow0$. Because every execution has cost at most $K_\beta$, we conclude that
\[
 \sup_{S\in\mathcal E_\beta(p,w)} C(S)
 =\sum_i w_i\sup_{S\in\mathcal E_\beta(p,w)} C_i(S)
 =K_\beta,
\]
proving~\eqref{eq:instance-sup}.

Both constructions use the true sizes to establish what the execution class permits. The second construction may share capacity among jobs at different normalized service levels, so it need not be a floor-boost schedule.

When can a single execution attain all individual completion-time bounds simultaneously? The only obstruction is that attaining one bound may force another job to finish too early. The following proposition characterizes this obstruction entirely in terms of the normalized job sizes.

\begin{proposition}[Attainment of the envelope supremum]
\label{prop:envelope-attainment}
Fix $\beta\ge1$ and let $x_1<\cdots<x_m$ be the distinct normalized job sizes in $(p,w)$. There exists an execution $S\in\mathcal E_\beta(p,w)$ with $C(S)=K_\beta$ if and only if
\[
 x_{k+1}>\beta x_k
 \qquad\text{for every } k<m \text{ such that } \beta x_k<x_m.
\]
\end{proposition}

\begin{proof}
\emph{Necessity.} Since all weights are positive, equality in $C(S)\le K_\beta$ requires $C_i=B_i$ for every job~$i$. By~\eqref{eq:completion-service}, this forces
\[
 h_j(C_i)=\min\{s_j,\beta s_i\}\qquad\text{for every pair } i,j.
\]
Suppose that $x_{k+1}\le\beta x_k<x_m$ for some $k<m$. Choose jobs $i,j$ with $s_i=x_k$ and $s_j=x_{k+1}$. Then $h_j(C_i)=s_j$, implying $C_j\le C_i$. On the other hand, every summand of $B_j$ in~\eqref{eq:kernel} is at least its counterpart in $B_i$, with strict inequality for any job of normalized size $x_m$. Consequently,
\[
 C_j=B_j>B_i=C_i,
\]
a contradiction.

\emph{Sufficiency.} Let $\ell=\min\{k:\beta x_k\ge x_m\}$. For $k=1,\ldots,\ell$, prescribe the normalized service of job~$j$ at time $T_k$ by
\[
 q_{kj}=\min\{s_j,\beta x_k\},\qquad T_k=\sum_j w_j q_{kj}.
\]
Starting from $q_{0j}=0$ and $T_0=0$, interpolate linearly between successive target vectors, as in the construction of Lemma~\ref{lem:instance-sharp}.

For every $k<\ell$, the strict separation $\beta x_k<x_{k+1}$ ensures that exactly the jobs of normalized size $x_k$ finish at $T_k$. At $T_\ell$, all remaining jobs finish simultaneously.

At the start of stage~$k$, all unfinished jobs have the same normalized service, zero for $k=1$ and $\beta x_{k-1}<x_k$ otherwise. Their targets lie in $[x_k,\beta x_k]$. Thus every stage has positive duration, and the pairwise envelope inequalities hold at both endpoints and hence throughout the stage by linearity. The definition of $T_k$ ensures that the service rates sum to one, so the resulting execution belongs to $\mathcal E_\beta(p,w)$.

Every job~$i$ finishing at $T_k$ for $k<\ell$ satisfies
\[
 C_i=T_k=\sum_j w_j\min\{s_j,\beta x_k\}=B_i.
\]
For every job~$i$ in the final stage, $\beta s_i\ge x_m$, so $C_i=T_\ell=\sum_j p_j=B_i$ as well. Therefore $C(S)=K_\beta$.
\end{proof}

\begin{remark}[The role of simultaneous leads]
The ability of multiple jobs to advance ahead of the floor is essential to the instance-wise sharpness of the envelope bound. For example, consider three unit-weight jobs with processing requirements $(1,3,4)$ and $\beta=2$. Then $(B_1,B_2,B_3)=(5,8,8)$, and Proposition~\ref{prop:envelope-attainment} guarantees an execution attaining $K_2=21$. In particular, the normalized service vectors $(1,2,2)$ and $(1,3,4)$ can be reached at times $5$ and $8$, respectively, by linear interpolation. Now impose the additional restriction that at most one unfinished job may lie strictly above the floor at any time, as in PDRR~\citep{anonymous2026ordinal}. Immediately before job~$1$ completes, at most one of the other two jobs can have received more than one unit of service, and neither can have received more than two. Consequently, $C_1\le4$ and the total cost is at most $20<K_2$. Thus, an additional restriction on simultaneous leads can strictly reduce the worst-case cost on a fixed instance even when the same pairwise service bounds apply.
\end{remark}

\subsection{Square-Root Upper Bound on the Cost Ratio}
\label{sec:regular-area}

Theorem~\ref{thm:envelope} gives the exact supremum $K_\beta$ on each instance. To compare it with $\OPTW$, recall that $I=K_1=2\OPTW-D$ by~\eqref{eq:smith-atoms}. Comparing individual pairs gives only $K_\beta\le\beta I$, since $\min\{s_j,\beta s_i\}\le\beta\min\{s_j,s_i\}$. To prove $K_\beta\le\sqrt{\beta}\,I$, we apply the rescaling argument from the unit-weight analysis of PDRR~\citep{anonymous2026ordinal} to the weighted tail function of the normalized job sizes.

\begin{proof}[Proof of~\eqref{eq:floor-boost-refined}]
\emph{Expressing the individual bounds as areas.}
For each normalized service level $x\ge0$, let
\[
 W(x)=\sum_{j:s_j>x}w_j
\]
be the total weight of jobs whose normalized size exceeds $x$. Unlike the unfinished weight $A(t)$ in~\eqref{eq:alive-weight-identity}, which depends on the schedule, $W(x)$ depends only on the instance.

To recover $B_i$, integrate $W(x)$ from $0$ to $\beta s_i$. Job~$j$ contributes its weight $w_j$ up to level $s_j$ or the integration limit $\beta s_i$, whichever comes first, so its area contribution is $w_j\min\{s_j,\beta s_i\}$. Summing over $j$ gives
\[
 B_i=\int_0^{\beta s_i}W(x)\,dx.
\]
Summing these integrals with weights $w_i$ and interchanging the sum and integral, job~$i$ contributes at level $x$ whenever $x<\beta s_i$, or equivalently $s_i>x/\beta$, so the weights of contributing jobs sum to $W(x/\beta)$. Hence
\begin{equation}
 K_\beta=\sum_i w_i\int_0^{\beta s_i}W(x)\,dx
 =\int_0^\infty W(x)W(x/\beta)\,dx,
 \qquad
 I=\int_0^\infty W(x)^2\,dx.
 \label{eq:tail-square}
\end{equation}
The identity for $I$ is the single-machine case of \citet{cole2011inner}. The proof of their Theorem~3.2 also expresses weighted sums of pairwise minima as inner products of tail functions. Here, $K_\beta$ pairs $W$ with a rescaled copy of itself.

\emph{Where the square root comes from.}
Only the second factor in the integral for $K_\beta$ depends on $\beta$. By Cauchy--Schwarz,
\[
 K_\beta\le
 \left(\int_0^\infty W(x)^2\,dx\right)^{1/2}
 \left(\int_0^\infty W(x/\beta)^2\,dx\right)^{1/2}.
\]
The first integral equals $I$. In the second, substituting $u=x/\beta$ gives
\[
 \int_0^\infty W(x/\beta)^2\,dx
 =\beta\int_0^\infty W(u)^2\,du=\beta I.
\]
Scaling the argument therefore multiplies just one of the two integrals by $\beta$. Taking its square root and using~\eqref{eq:smith-atoms} yields
\begin{equation}
 K_\beta\le\sqrt{I}\sqrt{\beta I}
 =\sqrt{\beta}\,I
 =\sqrt{\beta}\,(2\OPTW-D).
 \label{eq:service-integral-bound}
\end{equation}

\emph{Refining the bound for $n$ jobs.}
Dropping $D$ already gives $K_\beta\le 2\sqrt{\beta}\,\OPTW$. For fixed $n$, we retain $D$ and show that $I\le nD$. Since $I=2\OPTW-D$, this is equivalent to $D\ge 2\OPTW/(n+1)$, the weighted analogue of the diagonal bound in \citet[Lemma~3]{anonymous2026ordinal}.
At each level $x$, the sum defining $W(x)$ has at most $n$ terms, so Cauchy--Schwarz gives
\[
 W(x)^2\le n\sum_{j:s_j>x}w_j^2.
\]
Integrating over $x\ge0$, each term $w_j^2$ contributes over an interval of length $s_j$. Since $s_j=p_j/w_j$, we obtain
\[
 I\le n\sum_j w_j^2s_j=n\sum_j w_jp_j=nD.
\]
Substituting $D\ge I/n$ into $\OPTW=(I+D)/2$ gives
\[
 \frac{I}{\OPTW}=\frac{2I}{I+D}
 \le\frac{2I}{I+I/n}=\frac{2n}{n+1}.
\]
Combining this with $K_\beta\le\sqrt{\beta}\,I$ yields $K_\beta\le\frac{2n}{n+1}\sqrt{\beta}\,\OPTW$, as claimed in~\eqref{eq:floor-boost-refined}.
\end{proof}

For $\beta>1$, the proof also points directly to nearly tight instances. Equality in the Cauchy--Schwarz bound for $K_\beta$ would require $W(x/\beta)$ and $W(x)$ to be proportional; since their squared integrals are $\beta I$ and $I$, we would need
\[
 W(x/\beta)=\sqrt{\beta}\,W(x),
 \qquad\text{or equivalently}\qquad
 W(\beta x)=\frac{W(x)}{\sqrt{\beta}}
\]
for almost every $x>0$. This cannot hold near zero, where both $W(\beta x)$ and $W(x)$ equal the total weight of all jobs. In the next subsection, we approximate this scaling law over many geometric levels using groups of unit-weight jobs whose sizes grow by a factor of $\beta$ while their counts fall by a factor of approximately $\sqrt{\beta}$.

\subsection{Tightness with Repeated Boosts}
\label{sec:floor-boost-sharpness}

For every fixed job count $n$, the bound in~\eqref{eq:floor-boost-refined} is strictly below $2\sqrt{\beta}$. We now show that no smaller factor holds uniformly across all job counts, even for unit-weight jobs and floor-boost schedules. The same factor arises in the analysis of geometric rounds by \citet{jager2026lossy} under lossless preemption; here we show how repeated boosts allow a single job to delay every earlier group of jobs.

Write $C_{\rm all}$ for the cost of the execution we construct. To see what the construction must achieve, factor its cost ratio as
\[
 \frac{C_{\rm all}}{\OPTW}
 =\frac{C_{\rm all}}{K_\beta}
  \cdot\frac{K_\beta}{I}
  \cdot\frac{I}{\OPTW}.
\]
The three factors are bounded above by $1$, $\sqrt{\beta}$, and $2$, respectively. The first measures how closely a floor-boost schedule approaches the supremum over the entire envelope class, while the other two depend only on the instance. We construct a single family of instances and executions on which all three factors approach their bounds.

\begin{proof}[Proof idea for~\eqref{eq:sharp-class}]
For $\beta=1$, running WSETF on $n$ unit-weight jobs of size one yields a ratio of $2n/(n+1)\to 2$. For $\beta>1$, let $q=\sqrt{\beta}$ and follow the scaling law from Section~\ref{sec:regular-area}: choose integers $N\ge 1$ and $M\ge q^N$, a tolerance $0<\delta<\beta-1$, and geometric levels $H_k=\beta^k$. For $k=0,\ldots,N$, form group~$k$ from $m_k$ unit-weight jobs of size $p^{(k)}$, where
\begin{equation}
 m_k=\lfloor Mq^{-k}\rfloor,\qquad p^{(k)}=(1+\delta)H_k.
 \label{eq:chain-parameters}
\end{equation}
For $N\ge2$, the geometric sizes satisfy $p^{(1)}=\beta p^{(0)}<p^{(N)}$. By Proposition~\ref{prop:envelope-attainment}, no execution in $\mathcal E_\beta$ attains $K_\beta$ on these instances. Nevertheless, the following construction approaches this supremum in relative terms using only repeated boosts.

We run WSETF until all jobs reach $H_0=1$, and then proceed in stages. At the start of stage $k<N$, all surviving jobs in groups $k,\ldots,N$ sit at the floor $H_k$. Leaving group~$k$ at $H_k$ to anchor the floor, we boost every job in groups $k+1,\ldots,N$ one at a time up to $H_{k+1}$. Each boost adds $(\beta-1)H_k$ units of service—the exact limit allowed in $\mathcal F_{\beta-1}$—and leaves every boosted job unfinished because $p^{(\ell)}>H_{k+1}$ for all $\ell>k$. Resuming WSETF finishes group~$k$ at $p^{(k)}<H_{k+1}$ and advances the floor to $H_{k+1}$ for the next stage. Thus every job in group~$\ell$ receives $\ell$ boosts, one before each earlier group finishes.

Relative to WSETF alone (whose cost is $I$), each job in group~$\ell>k$ receives an extra $H_{k+1}-p^{(k)}=(\beta-1-\delta)H_k$ units of service before group~$k$ completes, yielding
\begin{equation}
 C_{\rm all}=I+(\beta-1-\delta)\sum_{0\le k<\ell\le N}m_km_\ell H_k.
 \label{eq:chain-all}
\end{equation}
At the completion of each job in group~$k$, earlier and same-group jobs ($\ell\le k$) already reach their full upper bounds while every later job ($\ell>k$) has received $1/(1+\delta)$ of its envelope allowance, so $C_{\rm all}/K_\beta\ge 1/(1+\delta)$ uniformly in $M$ and $N$. Fixing $N$ and $\delta$ and letting $M\to\infty$, $I$ grows quadratically in $M$ while $D$ grows linearly (and rounding effects in $m_k$ vanish), driving $I/\OPTW\to 2$. Next, letting $N\to\infty$, the geometric decay of group counts balances the growth of $H_k$ so that $K_\beta/I\to q=\sqrt{\beta}$. Finally, letting $\delta\downarrow 0$ sends $C_{\rm all}/K_\beta\to 1$, so the product approaches $2\sqrt{\beta}$. Together with~\eqref{eq:floor-boost-refined} and Lemma~\ref{lem:floor-boost-envelope}, this establishes both equalities in~\eqref{eq:sharp-class}. The complete asymptotic verification is given in Appendix~\ref{app:floor-boost-sharpness}.
\end{proof}

\paragraph{Implications for prediction-guided rules.}
Because the upper bound depends solely on the service allocations, robustness is guaranteed by the execution structure itself—completely decoupled from how predictions are trained, revised online, or combined with internal randomness. Any scheduler that remains non-idling and enforces the envelope therefore inherits the same worst-case guarantee automatically.

\begin{corollary}[Robustness under arbitrary predictions]
\label{thm:floor-boost}
Suppose a scheduling rule uses full capacity while jobs remain and enforces the service envelope with multiplier $\beta$ (that is, produces an execution in $\mathcal E_\beta(p,w)$) for every prediction history. Then every resulting execution $S$ satisfies pathwise
\[
 C(S)\le K_\beta\le 2\sqrt{\beta}\,\OPTW(p,w).
\]
In particular, any rule whose executions belong to $\mathcal F_c$ has robustness at most $2\sqrt{1+c}$, with no prescribed limit on the number of boosts per job.
\end{corollary}

\begin{proof}
Fix the instance, the prediction history, and any realization of internal randomness. Theorem~\ref{thm:envelope} bounds the cost of the resulting execution by $K_\beta$, and Theorem~\ref{thm:uniform-robustness} bounds $K_\beta$ by $2\sqrt{\beta}\,\OPTW(p,w)$. For $\mathcal F_c$, apply Lemma~\ref{lem:floor-boost-envelope} with $\beta=1+c$.
\end{proof}

The factor $2\sqrt{\beta}$ is sharp for the class, though an individual rule may admit fewer executions. For example, the weighted single-signal rule allows each job at most one boost, which rules out the repeated delays used above. Section~\ref{sec:consequences} shows that this restriction strictly improves the worst-case ratio for $\beta>1$ and separately analyzes the execution selected under correct predictions.

\section{Refining Execution Structure: Single Versus Repeated Boosts}
\label{sec:consequences}

Section~\ref{sec:packing} showed that tightening the service envelope $\mathcal E_\beta$ creates a direct trade-off: reducing $\beta$ lowers the uniform worst-case ratio $2\sqrt{\beta}$, but raises the minimum achievable cost on every instance. Yet the two extremes of $\mathcal E_\beta$ rely on qualitatively different executions. One boost per job already suffices to attain the minimum cost in~\eqref{eq:envelope-min} on every weighted instance (Proposition~\ref{prop:envelope-min}), whereas the tightness construction approaching $2\sqrt{\beta}$ in Section~\ref{sec:floor-boost-sharpness} requires the same job to regain priority repeatedly across successive floor levels.

Keeping the service envelope $\beta$ fixed, we prove that restricting each job to at most one boost preserves the minimum cost on every instance while strictly lowering the uniform worst-case ratio of floor-boost schedules. For every $\beta>1$,
\[
 \sup_{n,p,w}\ \sup_{S\in\mathcal F_{\beta-1}^{(1)}(p,w)}
 \frac{C(S)}{\OPTW(p,w)}
 <
 \sup_{n,p,w}\ \sup_{S\in\mathcal F_{\beta-1}(p,w)}
 \frac{C(S)}{\OPTW(p,w)}
 =2\sqrt{\beta}.
\]
The structural mechanism is localized delay: a single boost ending at normalized service $y$ can add delay relative to WSETF only to jobs whose normalized sizes fall in the single window $(y/\beta,y)$, collapsing global cross-group interference into interactions between adjacent size levels.

Section~\ref{sec:single-sharp} establishes this strict separation, characterizes the exact worst-case ratio $R_{\rm one}(\beta)$ of the one-boost class $\mathcal F_{\beta-1}^{(1)}$, and shows that the weighted single-signal rule saturates this structural bound. Section~\ref{sec:single-signal-guarantees} turns to the opposite extreme, showing how the single-signal rule attains the envelope minimum under accurate predictions and deriving the minimum envelope required for a prescribed consistency target. Section~\ref{sec:multiple-signals} completes the structural hierarchy: lifting the one-boost restriction via deferred activation restores the full ratio $2\sqrt{\beta}$ without changing cost under accurate first signals, whereas relaxing either the cutoff or the floor-return condition yields an unbounded ratio.

\subsection{The One-Boost Class: Strict Improvement and Exact Ratio}
\label{sec:single-sharp}

Excluding the repeated-boost construction of Section~\ref{sec:floor-boost-sharpness} does not by itself rule out other one-boost executions approaching $2\sqrt{\beta}$. We first prove a strict uniform improvement for the entire class $\mathcal F_{\beta-1}^{(1)}$, and then determine its exact worst-case ratio.

For $\beta\ge1$, write $q=\sqrt{\beta}$ and define the uniform worst-case ratio of the one-boost class by
\[
 R_{\rm one}(\beta)=
 \sup_{n,p,w}\ \sup_{S\in\mathcal F_{\beta-1}^{(1)}(p,w)}
 \frac{C(S)}{\OPTW(p,w)}.
\]
When $\beta=1$, no positive boost is permitted; WSETF has cost $I=2\OPTW-D$, whose ratio on $n$ unit-weight jobs of size~$1$ is $2n/(n+1)$, so $R_{\rm one}(1)=2$.

\begin{theorem}[Strict improvement with one boost per job]
\label{thm:single-sharp}
For every $\beta>1$ and $q=\sqrt{\beta}$,
\begin{equation}
 R_{\rm one}(\beta)\le 2q-\frac{2(q-1)}{q+2}<2q.
 \label{eq:ss-strict}
\end{equation}
\end{theorem}

\begin{proof}
\emph{The range of sizes affected by one boost.}
Fix $S\in\mathcal F_{\beta-1}^{(1)}(p,w)$. Under WSETF alone, job~$j$ has normalized service $\min\{s_i,s_j\}$ when job~$i$ completes. Writing $C_i=C_i(S)$ and $C_i^0$ for the completion time of job~$i$ under WSETF, subtracting the two service identities in~\eqref{eq:completion-service} gives
\[
 C_i-C_i^0=\sum_j w_j\bigl(h_j(C_i)-\min\{s_i,s_j\}\bigr).
\]
Let $y_j$ denote the normalized service of job~$j$ at the end of its boost, or $0$ if $j$ receives no boost. Because each job has at most one boost, the single endpoint $y_j$ governs its excess service before every job~$i$.

Suppose $h_j(C_i)>\min\{s_i,s_j\}$. Since $h_j(C_i)\le s_j$, we must have $h_j(C_i)>s_i$. While $i$ is unfinished, the floor satisfies $f(t)\le h_i(t)<s_i$, so WSETF cannot carry $j$ past $s_i$. Job~$j$ must therefore cross $s_i$ during its boost. This boost starts at some floor level $H<s_i$, and its duration limit~\eqref{eq:boost-length} gives $y_j\le\beta H$. Once above $s_i$, job~$j$ receives no further regular service before $i$ finishes and has no second boost. Hence
\[
 s_i<h_j(C_i)\le y_j\le\beta H<\beta s_i.
\]
Every positive contribution from job~$j$ therefore concerns jobs $i$ whose normalized sizes lie in the single window $(y_j/\beta,y_j)$.

\emph{Bounding extra service by an interval overlap.}
For $u\ge0$, write $J(u)=(u,\beta u]$ and let $|\cdot|$ denote interval length. Define
\[
 d_{ij}=\bigl|J(s_i)\cap(y_j/\beta,y_j]\bigr|.
\]
In the positive-excess case above, $y_j/\beta<s_i<y_j<\beta s_i$, so the intersection is $(s_i,y_j]$, whose length $y_j-s_i$ upper-bounds $h_j(C_i)-s_i$. When $h_j(C_i)\le\min\{s_i,s_j\}$, the same bound holds trivially because $d_{ij}\ge0$. Thus
\begin{equation}
 h_j(C_i)\le\min\{s_i,s_j\}+d_{ij}.
 \label{eq:one-boost-pair}
\end{equation}
Multiplying by $w_iw_j$ and summing over all ordered pairs via~\eqref{eq:pairwise-cost-decomposition} yields
\[
 C(S)\le I+E,\qquad E=\sum_{i,j}w_iw_jd_{ij},
\]
where $E$ upper-bounds the excess cost over WSETF (possibly strictly, since an overlap can be positive even when the realized delay is zero).

For $a\in\{s,y\}$, define $F_a(x)=\sum_i w_i\mathbf 1\{x\in J(a_i)\}$, the total weight of intervals covering~$x$. Since $x\in(y_j/\beta,y_j]$ if and only if $\beta x\in J(y_j)$, integrating $\mathbf 1\{x\in J(s_i)\}\mathbf 1\{\beta x\in J(y_j)\}$ recovers $d_{ij}$. Summing over all pairs and applying Cauchy--Schwarz with the substitution $u=\beta x$ (so $\int_0^\infty F_y(\beta x)^2\,dx=\|F_y\|_2^2/\beta$) gives
\begin{equation}
 E=\int_0^\infty F_s(x)F_y(\beta x)\,dx
 \le\frac{1}{q}\|F_s\|_2\|F_y\|_2.
 \label{eq:one-overlap}
\end{equation}

\emph{How the same overlap limits both norms.}
Expanding either squared norm gives
\[
 \|F_a\|_2^2=\sum_{i,j}w_iw_j\bigl|J(a_i)\cap J(a_j)\bigr|.
\]
Consider any pair with $s_i\le s_j$. Since $y_i\le s_i\le s_j$, we have $d_{ji}=0$. If $d_{ij}=0$, then $|J(a_i)\cap J(a_j)|\le |J(a_i)|\le(\beta-1)s_i$. If $d_{ij}>0$, then $y_j>s_i$; for either $a\in\{s,y\}$ we have $a_i\le s_i$ and $a_j\ge y_j$, so every point of $J(a_i)\cap J(a_j)$ lies in $J(s_i)$ strictly above $y_j$ (empty if $y_j\ge\beta s_i$), whereas the overlap interval $J(s_i)\cap(y_j/\beta,y_j]$ counted by $d_{ij}$ lies in $J(s_i)$ at or below $y_j$. Both intervals are disjoint subsets of $J(s_i)=(s_i,\beta s_i]$, so their combined length is at most $(\beta-1)s_i$. By symmetry of $i$ and $j$, every ordered pair satisfies
\[
 \bigl|J(a_i)\cap J(a_j)\bigr|+d_{ij}+d_{ji}
 \le(\beta-1)\min\{s_i,s_j\}.
\]
Summing over all ordered pairs with weights $w_iw_j$ contributes $E$ from $d_{ij}$ and another $E$ from $d_{ji}$, yielding
\[
 \|F_s\|_2^2\le(\beta-1)I-2E,\qquad
 \|F_y\|_2^2\le(\beta-1)I-2E.
\]
Substituting both bounds into~\eqref{eq:one-overlap} gives $qE\le(\beta-1)I-2E$, and hence $(q+2)E\le(\beta-1)I$. Finally, since $\OPTW=(I+D)/2\ge I/2$ and $\beta=q^2$,
\[
 \frac{C(S)}{\OPTW}
 \le 2+\frac{2E}{I}
 \le 2+\frac{2(q^2-1)}{q+2}
 =2q-\frac{2(q-1)}{q+2},
\]
which is strictly below $2q$ for every $q>1$.
\end{proof}

\paragraph{Exact characterization of $\mathcal F_{\beta-1}^{(1)}$ and saturation by the single-signal rule.}
Cauchy--Schwarz yields a strict improvement but discards the geometric alignment between service levels. To determine $R_{\rm one}(\beta)$ exactly, we decompose the overlap integral~\eqref{eq:one-overlap} across geometric grids $[u\beta^k,u\beta^{k+1})$, where multiplication by $\beta$ maps each level to its immediate successor.

Let $r=1/q$ and let $\mathcal Z$ be the set of all nonzero, nonnegative, finitely supported sequences on $\mathbb Z$. Define the adjacent-level variational quotient
\begin{equation}
 Q_r(z)=\frac{\sum_k z_kz_{k+1}}{\sum_{k,\ell}z_kz_\ell r^{|k-\ell|}},
 \qquad L(r)=\sup_{z\in\mathcal Z}Q_r(z).
 \label{eq:adjacent-quotient}
\end{equation}
On a geometric grid of normalized sizes $\beta^k$, the entry $z_k$ represents the total weight at level~$k$ rescaled by $q^k$; the numerator captures adjacent-level boost interactions, while the denominator captures the WSETF cost across all levels.

To test whether the structural bound of $\mathcal F_{\beta-1}^{(1)}$ is saturated by a concrete prediction-guided rule, let
\[
 R_{\rm SS}^{w}(\alpha,\rho)=\sup_{n,p,w,\pi}
 \frac{\ALG_w(p,w,\pi)}{\OPTW(p,w)}
\]
be the worst-case ratio of Algorithm~\ref{alg:weighted-single-signal}, and let $R_{\rm SS}^{1}(\alpha,\rho)$ denote the same supremum restricted to unit weights (when $\alpha\rho=1$, both equal~$2$ because the rule reduces to WSETF).

\begin{proposition}[Exact robustness of the one-boost class and the single-signal rule]
\label{prop:one-scale}
For every $\alpha,\rho\in(0,1]$ with $\beta=1/(\alpha\rho)>1$, $q=\sqrt{\beta}$, and $r=1/q$,
\[
 R_{\rm one}(\beta)
 =R_{\rm SS}^{w}(\alpha,\rho)
 =R_{\rm SS}^{1}(\alpha,\rho)
 =2+2(q-r)L(r).
\]
\end{proposition}

\begin{proof}[Proof idea]
For the structural upper bound, Lemma~\ref{lem:one-grid} in Appendix~\ref{app:one-scale} slices~\eqref{eq:one-overlap} across geometric grids $[u\beta^k,u\beta^{k+1})$ and iteratively shortens each grid without decreasing the ratio until every level interacts only with its immediate predecessor, yielding $E\le(q-r)L(r)I$. Together with $C(S)\le I+E$, $\OPTW\ge I/2$, and Proposition~\ref{prop:membership}, this gives $R_{\rm SS}^{1}(\alpha,\rho)\le R_{\rm SS}^{w}(\alpha,\rho)\le R_{\rm one}(\beta)\le 2+2(q-r)L(r)$.

For the matching unit-weight lower bound, we witness saturation using Algorithm~\ref{alg:weighted-single-signal}. Adapting Section~\ref{sec:floor-boost-sharpness} so that only the next group advances ahead of each finishing group, set $H_k=\beta^k$ for $k=0,\ldots,N$ and create $n_k\ge1$ unit-weight jobs with size $p^{(k)}=(1+\delta)H_k$ and prediction $\pi^{(k)}=\rho H_k$, so each job signals once at $H_k/\beta$ and stops at cutoff $H_k$. After group~$0$ signals at $1/\beta$ and boosts to $H_0=1$ (with WSETF then bringing groups $1,\ldots,N$ up to $H_0=1$), at each stage $k<N$ groups $k,\ldots,N$ sit at floor $H_k$ and only group~$k+1$ signals, boosting its jobs to $H_{k+1}$ while group~$k$ anchors the floor. Thus only group~$k+1$ adds delay when group~$k$ completes, reducing the all-pairs sum in~\eqref{eq:chain-all} to adjacent groups:
\begin{equation}
 C_{\rm next}=I+(\beta-1-\delta)\sum_{k=0}^{N-1}n_kn_{k+1}H_k.
 \label{eq:chain-next}
\end{equation}
For any positive sequence $z$ on $\{0,\ldots,N\}$, setting $n_k=\lfloor Mq^{-k}z_k\rfloor$ and letting $M\to\infty$ followed by $\delta\downarrow0$ drives $C_{\rm next}/\OPTW$ to $2+2(q-r)Q_r(z)$. Taking the supremum over $z\in\mathcal Z$ matches the upper bound. The full proof is given in Appendix~\ref{app:prop-one-scale}.
\end{proof}

Evaluating $Q_r(z)$ on explicit blocks of ones and applying the spectral analysis in Appendices~\ref{app:closed-form}--\ref{app:finite-spectrum} yields explicit bounds and a closed form for $R_{\rm one}(\beta)$.

\begin{corollary}[Closed-form bounds and asymptotic constant]
\label{cor:single-closed-form}
For every $\alpha,\rho\in(0,1]$ with $\beta=1/(\alpha\rho)>1$ and $q=\sqrt{\beta}$,
\begin{equation}
 \max\{1+q,\,2q-2+2/q\}\le R_{\rm one}(\beta)=R_{\rm SS}^{w}(\alpha,\rho)
 \le 2q-\frac{2(q-1)}{q+2}.
 \label{eq:ss-sandwich}
\end{equation}
Moreover, whenever $q\ge 2+\sqrt3$ (equivalently, $\alpha\rho\le 7-4\sqrt3$),
\begin{equation}
 R_{\rm one}(\beta)=R_{\rm SS}^{w}(\alpha,\rho)=2q-2+2/q,
 \label{eq:single-exact}
\end{equation}
whereas for $1<q<2+\sqrt3$, $L(r)$ is given by the finite generalized-eigenvalue formula in Proposition~\ref{prop:finite-spectrum}. In particular,
\begin{equation}
 \lim_{\alpha\rho\downarrow0}\sqrt{\alpha\rho}\,R_{\rm SS}^{w}(\alpha,\rho)=2.
 \label{eq:leading-constant}
\end{equation}
\end{corollary}

\begin{proof}
Two consecutive ones in $z$ (and zeros elsewhere) give $Q_r(z)=1/(2+2r)$, yielding the lower bound $2+(q-r)/(1+r)=1+q$ via Proposition~\ref{prop:one-scale}. For $m$ consecutive ones, there are $m-d$ pairs at distance $d$ in each direction ($1\le d<m$). Dividing numerator and denominator by $m$ and using $\sum_{d\ge1}r^d=r/(1-r)$ gives
\begin{equation}
 Q_r(z)=\frac{m-1}{m+2\sum_{d=1}^{m-1}(m-d)r^d}
 \longrightarrow\frac{1}{1+2\sum_{d\ge1}r^d}=\frac{1-r}{1+r}
 \qquad(m\to\infty),
 \label{eq:one-long-block}
\end{equation}
which yields the lower bound $2+2(q-r)(1-r)/(1+r)=2q-2+2/q$ via Proposition~\ref{prop:one-scale}. Combining both lower bounds with Theorem~\ref{thm:single-sharp} gives~\eqref{eq:ss-sandwich}. For $q\ge 2+\sqrt3$ (i.e., $r\le 2-\sqrt3$), Lemma~\ref{lem:closed-form} proves $L(r)=(1-r)/(1+r)$, establishing~\eqref{eq:single-exact}. Dividing~\eqref{eq:single-exact} by $q=1/\sqrt{\alpha\rho}$ and letting $q\to\infty$ gives~\eqref{eq:leading-constant}.
\end{proof}

For the original unit-weight single-signal algorithm of \citet[Appendix~A.4]{benomar2025progress}, membership in $\mathcal E_\beta$ alone sharpens their robustness bound from $1+\beta$ to $2\sqrt{\beta}$ without changing the algorithm. Membership in the smaller one-boost class $\mathcal F_{\beta-1}^{(1)}$ gives a further strict improvement for every $\beta>1$: by~\eqref{eq:single-exact}, the additive reduction relative to $2\sqrt{\beta}$ approaches~$2$ as $\beta$ grows, while the leading constant remains~$2$.

\subsection{Attaining the Envelope Minimum and Selecting the Envelope}
\label{sec:single-signal-guarantees}

Section~\ref{sec:single-sharp} characterized the worst-case endpoint of $\mathcal F_{\beta-1}^{(1)}$. We now show that Algorithm~\ref{alg:weighted-single-signal} also attains the best-case endpoint of the envelope under accurate predictions, confirming that the one-boost restriction incurs no loss in consistency.

\begin{corollary}[Single-signal robustness and consistency]
\label{cor:single}
For every $\alpha,\rho\in(0,1]$, every weighted instance $(p,w)$, and every prediction vector $\pi\ge0$,
\begin{align}
 \ALG_w(p,w,\pi)&\le K_{1/(\alpha\rho)}
 \le\frac{2\OPTW(p,w)-D}{\sqrt{\alpha\rho}},
 \label{eq:single-signal-robustness}\\
 \ALG_w(p,w,p)&=\OPTW(p,w)+\alpha\bigl(\OPTW(p,w)-D\bigr).
 \label{eq:single-signal-consistency}
\end{align}
Consequently, the rule is $2/\sqrt{\alpha\rho}$-robust (and strictly better for $\alpha\rho<1$, with exact ratio $R_{\rm one}(1/(\alpha\rho))$) and $(1+\alpha)$-consistent.
\end{corollary}

\begin{proof}
\emph{Arbitrary predictions.}
Set $\beta=1/(\alpha\rho)$. Proposition~\ref{prop:membership} places every execution in $\mathcal E_\beta(p,w)$, so~\eqref{eq:instance-sup} and~\eqref{eq:floor-boost-refined} immediately yield~\eqref{eq:single-signal-robustness}.

\emph{Correct predictions.}
Suppose $\pi=p$. Job~$j$ reaches its checkpoint at normalized service $\alpha s_j$, and its cutoff is $p_j/\rho\ge p_j$, so every boost completes its job. Each positive-duration boost therefore lasts exactly
\[
 p_j-\alpha p_j=(1/\alpha-1)e_j(t_b).
\]
By Lemma~\ref{lem:floor-boost-envelope}, this execution belongs to $\mathcal E_{1/\alpha}(p,w)$ even when $\rho<1$.

We verify by induction across WSETF phases the invariant that at the start of each phase, all remaining jobs share a common normalized service level strictly below each of their normalized checkpoints $\alpha s_j$. Initially all jobs are at level $0<\alpha s_j$. Given the invariant, let $s_\star$ be the smallest remaining normalized size. WSETF raises all surviving jobs together to $\alpha s_\star$, with no job finishing earlier because every remaining job has normalized size at least $s_\star$. If $\alpha<1$, exactly the jobs with $s_j=s_\star$ signal at this level and finish during their turns in the boost queue; if $\alpha=1$, they finish at their checkpoints without a boost. In both cases, every surviving job~$j$ remains at $\alpha s_\star<\alpha s_j$, restoring the invariant.

Hence the rule completes jobs in Smith's order, and whenever job~$i$ finishes, every later job in this order has normalized service $\alpha s_i$. These are precisely the equality conditions in Proposition~\ref{prop:envelope-min} for multiplier $1/\alpha$, so~\eqref{eq:envelope-min} gives~\eqref{eq:single-signal-consistency}. Both ratio guarantees follow from $D\ge0$ (and the exact robustness follows from Proposition~\ref{prop:one-scale}).
\end{proof}

\paragraph{Attaining the class minimum when $\rho<1$.}
For fixed $\alpha$, the cost under exact predictions does not depend on $\rho$. When $\rho=1$, the realized multiplier $1/\alpha$ coincides with the common envelope multiplier $\beta=1/(\alpha\rho)$. When $\rho<1$, the envelope $\mathcal E_\beta$ is wider, yet Algorithm~\ref{alg:weighted-single-signal} still attains its exact minimum at the scaled prediction $\pi=\rho p$, which sets checkpoint $p_j/\beta$ and cutoff $p_j$ for every job~$j$—matching exact predictions with parameters $(1/\beta,1)$. Since every execution lies in $\mathcal E_\beta(p,w)$,
\[
 \min_{\pi\ge0}\ALG_w(p,w,\pi)
 =\min_{S\in\mathcal E_\beta(p,w)}C(S)
 =\OPTW(p,w)+\frac{\OPTW(p,w)-D}{\beta}.
\]

\paragraph{Envelope necessity for a consistency target.}
Fix $0<\alpha\le1$. As noted in Remark~\ref{rem:envelope-tradeoff}, any non-idling rule confined to $\mathcal E_\beta$ across all instances and predictions that achieves $(1+\alpha)$-consistency must satisfy $\beta\ge1/\alpha$. Indeed, on $n$ unit-weight jobs of size~$1$ ($D=n$, $\OPTW=n(n+1)/2$),~\eqref{eq:envelope-min} forces $C(S)/\OPTW\ge 1+\frac{n-1}{(n+1)\beta}$, and letting $n\to\infty$ yields $\beta\ge1/\alpha$. The single-signal rule with $\rho=1$ attains this threshold by Proposition~\ref{prop:membership} and Corollary~\ref{cor:single}.

The same argument determines the smallest cutoff compatible with $(1+\alpha)$-consistency: keeping checkpoint $\alpha\pi_j$ and capping each boost at completion or total service $\kappa e_j(t_b)$ ($\kappa\ge1$) places every execution in $\mathcal E_\kappa$ by Lemma~\ref{lem:floor-boost-envelope}, so $\kappa\ge1/\alpha$ is necessary, and it is sufficient via $\rho=1/(\alpha\kappa)$ in Corollary~\ref{cor:single}.

By Theorem~\ref{thm:uniform-robustness}, the tightest feasible envelope $\beta=1/\alpha$ yields the class robustness factor $2/\sqrt{\alpha}$. This matches the optimal order among deterministic $(1+\alpha)$-consistent rules with static processing-time predictions: taking $n=\lceil\alpha^{-1/2}\rceil$ in the unit-weight lower bound of \citet[Theorem~1.3]{wei2020optimal} yields $\Omega(\alpha^{-1/2})$ as $\alpha\downarrow0$. Section~\ref{sec:single-sharp} showed that keeping $\beta$ fixed while moving from $\mathcal E_\beta$ to $\mathcal F_{\beta-1}^{(1)}$ improves this bound strictly without raising the minimum cost.

\subsection{Repeated Boosts and Structural Violations}
\label{sec:multiple-signals}

We now examine the remaining boundaries of the structural hierarchy: lifting the one-boost cap while keeping the floor-boost envelope intact, and relaxing either of the two defining constraints of floor-boost schedules.

Because repeated signals need not arise from static predictions with parameters $(\alpha,\rho)$, we write $\kappa\ge1$ directly for the activation envelope multiplier (playing the role of $\beta$). Under repeated guidance, a predictor may recommend the same job multiple times; each return to the floor enables a fresh boost that can delay a new group of jobs while still respecting $\mathcal F_{\kappa-1}$.

\paragraph{Minimal deferred-activation mechanism.}
To realize repeated boosts inside $\mathcal F_{\kappa-1}$ without presupposing a specific predictor, we separate \emph{signal arrival} (a request for priority) from \emph{activation} (granting exclusive service). Signals may depend on the observed history, with finitely many arrivals in every bounded time interval. The rule enforces three structural conditions:
\begin{enumerate}
  \item \emph{Records and floor visits.} At each event, completions are processed first (discarding records of finished jobs), and each new signal for an unfinished job is stored as a separate pending record; arrivals during a boost do not interrupt it. Each job begins its first \emph{floor visit} at time~$0$ and starts a new visit whenever it returns to the floor after being strictly above it (including via a jump in the floor upon another job's completion).
  \item \emph{Eligibility and activation.} A job is eligible if it has a pending record, lies at the floor, and has not used an activation on its current floor visit. Whenever no boost is running, the rule activates the first eligible job in a fixed tie order, consumes its oldest record (breaking ties deterministically), and marks its current floor visit as used even if the activation has zero duration. When no job is eligible, it runs WSETF until a signal arrives, a job completes, or a job rejoins the floor.
  \item \emph{Cutoff duration.} At activation time $t_b$ with attained service $e_b^{\rm act}=e_{j(b)}(t_b)$, the selected job runs alone until completion or until its cumulative service reaches $\kappa e_b^{\rm act}$ (for the upper bound, any shorter duration chosen at activation is also permitted):
  \begin{equation}
   0\le L_b\le(\kappa-1)e_b^{\rm act}.
   \label{eq:deferred-boost-duration}
  \end{equation}
  Only positive-duration activations count as boosts.
\end{enumerate}

\begin{corollary}[Sharp robustness under repeated signals]
\label{cor:multiple-signals}
For every $\kappa\ge1$ and every admissible signal history, the deferred-activation rule produces an execution $S\in\mathcal F_{\kappa-1}(p,w)$ and satisfies
\begin{equation}
 C(S)\le K_\kappa\le2\sqrt{\kappa}\,\OPTW(p,w).
 \label{eq:deferred-multi-signal-robustness}
\end{equation}
The bound requires no preset limit on the number of boosts per job. If every activation runs until completion or the cutoff, the uniform factor $2\sqrt{\kappa}$ is sharp even for unit-weight jobs with all signals arriving at a single time.
\end{corollary}

\begin{proof}[Proof idea]
Each activation consumes a distinct pending record, starts at the floor, and satisfies~\eqref{eq:deferred-boost-duration}, so the execution has finitely many events in every bounded interval and lies in $\mathcal F_{\kappa-1}(p,w)$; Corollary~\ref{thm:floor-boost} then gives~\eqref{eq:deferred-multi-signal-robustness}.

For sharpness when $\kappa>1$, take the unit-weight groups in~\eqref{eq:chain-parameters} with $\beta=\kappa$. Run WSETF with no signals until every job reaches service~$1$ (at time~$n$), then deliver $\ell$ simultaneous signals to each job in group~$\ell$ ($\ell=0,\ldots,N$) and no further signals thereafter. Because each job can use at most one pending record per floor visit, the deferred rule paces these queued records across the successive floor levels $H_0,H_1,\ldots,H_N$: at stage~$k$, every later group advances to $H_{k+1}$, and the completion of group~$k$ triggers a fresh floor visit at $H_{k+1}$. This reproduces the repeated-boost execution with cost $C_{\rm all}$ in~\eqref{eq:chain-all}, whose ratio approaches $2\sqrt{\kappa}$. The full inductive proof is given in Appendix~\ref{app:multiple-signals}.
\end{proof}

Comparing the two constructions on the same instance ($\beta=\kappa>1$, $n_k=m_k$ in~\eqref{eq:chain-next}) isolates the exact structural difference between $\mathcal F_{\kappa-1}^{(1)}$ and $\mathcal F_{\kappa-1}$. Under one boost per job, only the immediate next group~$k+1$ adds delay when group~$k$ finishes; under repeated boosts, every later group $\ell>k$ contributes across successive floor visits. Subtracting~\eqref{eq:chain-next} from~\eqref{eq:chain-all} gives
\[
 C_{\rm all}-C_{\rm next}
 =(\kappa-1-\delta)\sum_{k=0}^{N-2}\sum_{\ell=k+2}^N m_km_\ell H_k.
\]

\paragraph{Identical cost under accurate first signals.}
The extra delay above occurs only when a job remains unfinished at its first cutoff. Whenever truthful first signals allow each boosted job to finish during its first activation, the option to boost again is never exercised and both structural realizations incur the exact same cost.

\begin{proposition}[Consistency with truthful first signals]
\label{prop:deferred-first-signal-consistency}
Fix $\alpha\in(0,1]$ and $\kappa\ge1/\alpha$. Suppose no job~$j$ signals before receiving $\alpha p_j$ units of service and every job still unfinished at that checkpoint emits its first signal there, with precedence over any simultaneous signals for the same job. If each first activation runs until completion or the cutoff, then for arbitrary subsequent signals,
\begin{equation}
 C(S)=\OPTW(p,w)+\alpha\bigl(\OPTW(p,w)-D\bigr).
 \label{eq:deferred-first-signal-consistency}
\end{equation}
In particular, the deferred-activation rule is $(1+\alpha)$-consistent.
\end{proposition}

\begin{proof}
If $\alpha=1$, every job completes at its checkpoint; since completions take precedence, the rule runs WSETF with cost $I=2\OPTW-D$.

Suppose $\alpha<1$. Before its first signal, job~$j$ receives service only under WSETF, so it reaches $\alpha p_j$ at the floor with its current floor visit unused. If other eligible jobs run first, $j$ receives no service during their boosts, and the floor neither decreases nor rises above $h_j$; hence $j$ remains eligible and its first record activates before WSETF resumes. At activation, job~$j$ still has service $\alpha p_j$, so its cutoff $\kappa\alpha p_j\ge p_j$ completes it. Subsequent signals for $j$ neither precede its first record nor interrupt the boost, and are discarded at completion. Removing all later signals therefore leaves the execution unchanged. With the same tie order, this matches Algorithm~\ref{alg:weighted-single-signal} with $\pi=p$ and $\rho=1/(\alpha\kappa)\in(0,1]$, so~\eqref{eq:single-signal-consistency} yields~\eqref{eq:deferred-first-signal-consistency}.
\end{proof}

Setting $\kappa=\beta=1/(\alpha\rho)>1$ with full-length activations summarizes the structural separation: under accurate guidance, the single-signal rule ($\mathcal F_{\beta-1}^{(1)}$) and the deferred-activation rule ($\mathcal F_{\beta-1}$) incur the exact same cost on every instance; under arbitrary guidance, their worst-case ratios separate strictly at $R_{\rm one}(\beta)<2\sqrt{\beta}$.

\paragraph{Structural necessity of the cutoff and floor-return conditions.}
Finally, we verify that both defining constraints of floor-boost schedules are individually indispensable: the cutoff limits how far a job advances in one boost, while the floor-return requirement limits when it can advance again. Relaxing either condition destroys uniform robustness.

\begin{proposition}[Unbounded ratios for two relaxations]
\label{prop:unsafe}
Removing the cutoff from Algorithm~\ref{alg:weighted-single-signal} and serving each signaling job to completion gives an unbounded worst-case ratio. For any fixed $\kappa>1$, the ratio is also unbounded if the deferred-activation rule grants an immediate renewal whenever the current job signals at its cutoff above the floor, with each activation running until completion or its own cutoff.
\end{proposition}

\begin{proof}
Consider $n\ge2$ unit-weight jobs: one long job of size $n^3$ and $n-1$ short jobs of size~$1$. In both variants, WSETF runs until every job reaches service $1/2$, at which point only the long job signals.

In the first variant, set the long job's prediction to $1/(2\alpha)$ and each short job's prediction to $1/\alpha$. The long job signals at service $1/2$, while the short jobs have checkpoints at completion; without a cutoff, the long job retains the machine until completion.

In the second variant, let the long job signal again at each cutoff while unfinished. Its successive targets are $\kappa/2,\kappa^2/2,\ldots$; since $\kappa>1$, finitely many activations finish it, each respecting its duration cap while the floor stays fixed at $1/2$.

In both variants, the long job finishes first at time $n/2+(n^3-1/2)\ge n^3$, so all $n$ completion times are at least $n^3$. Smith's rule finishes the short jobs at times $1,\ldots,n-1$ and the long job at time $n-1+n^3$. Hence
\[
 \frac{C(S)}{\OPTW}
 \ge\frac{n^4}{n^3+n-1+n(n-1)/2}
 \longrightarrow\infty.
\]
\end{proof}

Both relaxations allow a single job to hold the machine indefinitely while all other jobs stall at the same service level. Section~\ref{app:experiments} illustrates how repeated boosts accumulate delay on synthetic instances and examines how enforcing or relaxing these structural restrictions affects scheduling cost under learned predictions on real computing traces.

\section{Experimental Results: Execution Structure and Scheduling Cost}
\label{app:experiments}

Our experiments separate the worst-case guarantees shared by an execution class from the realized cost of the specific execution a rule selects. We organize the evaluation around three progressive questions: (i)~mechanistically, how repeated boosts accumulate cross-group delay on the synthetic tightness instances (Section~\ref{sec:experiment-geometry}); (ii)~on production computing traces with learned predictions, how enforcing the service envelope and restricting to one boost affect tail safety versus average cost (Section~\ref{sec:execution-ablation}); and (iii)~within a fixed execution class and predicted job order, how the direction of prediction errors interacts with cutoff placement (Section~\ref{sec:signed-errors}).

\subsection{Experimental Setup}
\label{sec:experiment-setup}

Throughout, we report the cost ratio $R=C(S)/\OPTW(p,w)$.

To visualize the structural separation between $\mathcal F_{\beta-1}^{(1)}$ and $\mathcal F_{\beta-1}$, we evaluate~\eqref{eq:chain-next} and~\eqref{eq:chain-all} on the same geometric instances under $\beta=16$. Each instance has $m$ groups, where group~$k$ ($k=0,\ldots,m-1$) contains $4^{m-1-k}$ unit-weight jobs of size $(1+m^{-2})16^k$. Aggregating costs by group lets us scale up to $m=128$ groups.

For trace-driven evaluation, we construct $174$ batches from Alibaba PAI~\citep{weng2022mlaas} and $1{,}411$ batches from Google Borg~\citep{wilkes2011google,reiss2011google}. Each batch consists of $64$ jobs available at time zero on a single unit-speed machine, using recorded runtimes as processing requirements, synthetic priority weights on PAI, and priority-derived weights on Borg (omitting cluster placement and contention). On each trace, we train five CatBoost~\citep{prokhorenkova2018catboost} duration predictors from submission-time features; for every batch and model fit, all scheduling rules receive the identical predictions and tie-breaking order.

We compare four rules across $870$ PAI runs and $7{,}055$ Borg runs per rule. Three enforce the same service envelope $\beta=4$: the \emph{rate-based rule} of Section~\ref{sec:execution-structure} (assigning multiplier $4$ to the unfinished job with smallest $\pi_j/w_j$ and $1$ to all others), the \emph{one-boost rule} (Algorithm~\ref{alg:weighted-single-signal} with checkpoint $\pi_j/4$ and cutoff $\pi_j$, lying in $\mathcal F_3^{(1)}$), and the \emph{two-boost rule} (which stores a second request at the same checkpoint, activatable only after returning to the floor with cutoff $4\pi_j$, lying in $\mathcal F_3$). The fourth rule, \emph{NoCutoff}, removes the cutoff and serves each signaling job to completion. Full data-selection, training, and simulation details appear in Appendix~\ref{app:learning-details}.

\subsection{How Repeated Boosts Accumulate Delay}
\label{sec:experiment-geometry}

\begin{figure}[!t]
  \centering
  \includegraphics[width=\linewidth]{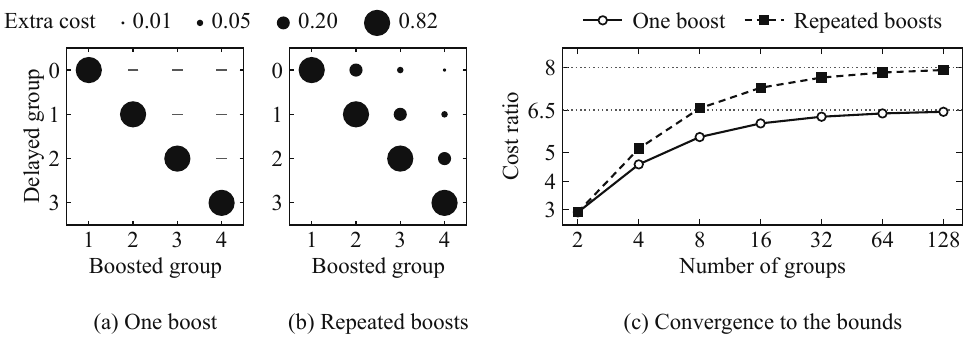}
  \caption{Cross-group delay accumulation and convergence to sharp worst-case bounds under $\beta = 16$. Panels (a) and (b) decompose the excess cost over WSETF (normalized by $\mathrm{OPT}_w$) on the synthetic geometric instance ($m = 5$ groups) under one-boost ($\mathcal{F}_{15}^{(1)}$) and repeated-boost ($\mathcal{F}_{15}$) executions; circle areas share a common scale and represent the delay imposed by boosted group $\ell$ on delayed group $k$, with dashes indicating zero contribution for $\ell > k$. Panel (c) tracks the cost ratio as the number of groups scales to $m = 128$, with horizontal dotted lines marking the sharp theoretical bounds $R_{\mathrm{one}}(16) = 6.5$ and $2\sqrt{16} = 8$.}
  \label{fig:boost-geometry}
\end{figure}

On the synthetic instances with $\beta=16$, Figure~\ref{fig:boost-geometry}(a) and~(b) map which earlier groups wait longer when jobs in column~$\ell$ receive priority. Under one boost per job, each boost delays only the immediate preceding group---for instance, the single job in group~$4$ delays only group~$3$. Under repeated boosts, that same job regains priority at successive floor levels and delays all four earlier groups.

Crucially, total boost count alone hides this structural mechanism: with $m=5$ groups, the repeated-boost execution uses far fewer boosts ($112$ versus $341$) yet incurs a higher cost ratio ($5.704$ versus $4.974$), because a few long jobs repeatedly delaying many short jobs dominate total cost. Scaling to $m=128$ groups drives the cost ratios to $6.443$ with one boost and $7.912$ with repeated boosts, closely approaching the respective sharp theoretical bounds of $6.5$ and $8$ (Figure~\ref{fig:boost-geometry}(c)).

\subsection{Enforcing Versus Refining the Service Envelope on Production Traces}
\label{sec:execution-ablation}
\label{sec:experiment-results}

Holding learned CatBoost predictions fixed on PAI and Borg, we isolate the empirical effect of each structural restriction in turn: first enforcing the service envelope (\emph{NoCutoff} versus the three $\mathcal E_4$ rules), and then refining $\mathcal E_4$ to the one-boost subclass $\mathcal F_3^{(1)}$.

\paragraph{Enforcing the envelope cutoff: tail protection versus forecast alignment.}
To verify envelope adherence directly from an execution trace,  we measure the peak relative lead of any job while receiving service by
\[
    L = \max_{j\in J}
    \operatorname*{ess\,sup}_{t:\,r_j(t)>0}
    \frac{h_j(t)}{f(t)},
\]
with the conventions $0/0=0$ and $x/0=+\infty$ for $x>0$.
Thus, $L\le 4$ is equivalent to satisfying the service envelope with multiplier $\beta=4$. For any non-idling execution on batch~$b$, Theorem~\ref{thm:envelope} therefore yields
\begin{equation}
    L\le 4 \quad\Longrightarrow\quad
    \underbrace{
        1+\frac14\left(1-\frac{D}{\OPTW}\right)
    }_{R_b^-}
    \ \le\ R\ \le\
    \underbrace{
        \frac{K_4}{\OPTW}
    }_{R_b^+}.
    \label{eq:trace-class-range}
\end{equation}
Both bounds depend only on the processing requirements and weights of the jobs in the batch. Under perfect predictions, both capped boost rules attained $R_b^-$ on every batch, while the offline construction of Lemma~\ref{lem:instance-sharp} with $\varepsilon=10^{-3}$ achieved a cost ratio of at least $99.9\%$ of $R_b^+$ on every batch.
\begin{table}[!htbp]
  \centering
  \caption{Counts and cost ratios for $870$ PAI and $7{,}055$ Borg runs per rule. We compute the 95th percentile across batches for each fit and average the five values.}
  \label{tab:lead-check}
  \small
  \begin{tabular}{@{}llrrrrr@{}}
  \toprule
  Trace & Rule & $L>4$ & $R<R_b^-$ & $R>R_b^+$ & Mean $R$ & P95 of $R$ \\
  \midrule
  PAI & Rate-based & 0 & 0 & 0 & 1.824 & 1.992 \\
      & One boost & 0 & 0 & 0 & 1.738 & 2.191 \\
      & Up to two boosts & 0 & 0 & 0 & 1.693 & 2.073 \\
      & NoCutoff & 845 & 10 & 123 & 2.148 & 4.973 \\
  \midrule
  Borg & Rate-based & 0 & 0 & 0 & 1.788 & 1.911 \\
       & One boost & 0 & 0 & 0 & 1.813 & 2.008 \\
       & Up to two boosts & 0 & 0 & 0 & 1.708 & 1.882 \\
       & NoCutoff & 7{,}055 & 53 & 68 & 1.507 & 1.986 \\
  \bottomrule
  \end{tabular}
\end{table}

\begin{figure}[!t]
  \centering
  \includegraphics[width=\linewidth]{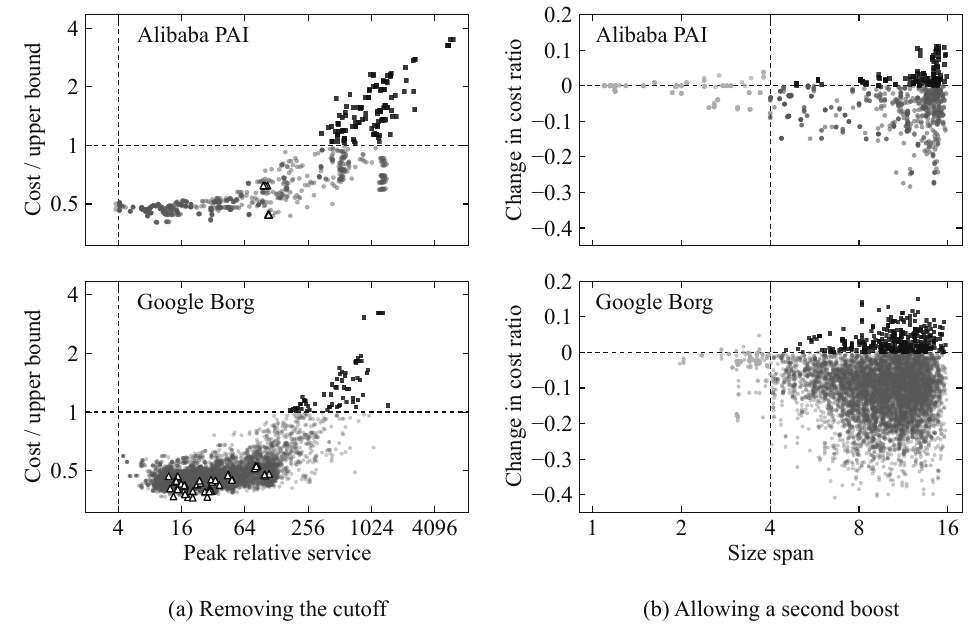}
  \caption{Empirical effects of removing the service-envelope cutoff and allowing a second boost on Alibaba PAI and Google Borg ($\beta = 4$). Each marker corresponds to one batch–model fit pair. (a) Ratio of realized cost to the batch-specific envelope upper bound ($R / R_b^+$) versus peak relative service lead ($L$) under NoCutoff; squares denote runs exceeding $R_b^+$ and triangles denote runs falling below $R_b^-$. (b) Paired cost-ratio difference ($R_2 - R_1$) versus delayed-job size span ($T$) when permitting up to two boosts per job under the same $\beta = 4$ envelope, where $R_k$ is the cost ratio with at most $k$ boosts per job and $T \ge 4$ certifies exit from $\mathcal{F}_3^{(1)}$.}
  \label{fig:execution-tests}
\end{figure}

As Table~\ref{tab:lead-check} confirms, all three rules enforcing $\mathcal E_4$ satisfied $L\le 4$ and remained strictly within $[R_b^-,R_b^+]$ on every run. Removing the cutoff violated $L\le 4$ on $845$ of $870$ PAI runs and all $7{,}055$ Borg runs, yet produced sharply opposite effects on mean cost across the two traces: on PAI, \emph{NoCutoff} raised the mean ratio from $1.738$ to $2.148$ and more than doubled the 95th percentile ($2.191$ to $4.973$); on Borg, it lowered the mean from $1.813$ to $1.507$. Note also that cost alone cannot certify class membership: among runs with $L>4$, $712$ of $845$ on PAI and $6{,}934$ of $7{,}055$ on Borg still fell inside $[R_b^-,R_b^+]$ (Figure~\ref{fig:execution-tests}(a)), and in $40$ PAI and $52$ Borg runs $R$ exceeded $R_b^+$ while remaining below the uniform factor~$4$.

\begin{table}[!htbp]
  \centering
  \caption{Mean cost ratios for the baselines and controls. Unit weights change both the objective and the offline optimum. Permutations use the original weights.}
  \label{tab:trace-controls}
  \small
  \begin{tabular}{@{}llrr@{}}
  \toprule
  Setting & Rule & PAI & Borg \\
  \midrule
  Original weights & WSETF & 1.864 & 1.864 \\
   & Predicted Smith order & 2.258 & 1.311 \\
  \midrule
  Unit weights & Rate-based & 1.874 & 1.805 \\
   & One boost & 1.690 & 1.836 \\
   & Up to two boosts & 1.659 & 1.713 \\
   & NoCutoff & 2.229 & 1.517 \\
  \midrule
  Permuted predictions & One boost & 1.738 & 1.874 \\
   & Up to two boosts & 1.735 & 1.876 \\
   & NoCutoff & 3.401 & 3.252 \\
  \bottomrule
  \end{tabular}
\end{table}

Table~\ref{tab:trace-controls} explains why the two traces diverge. Although normalized absolute error $\sum_j|\pi_j-p_j|/\sum_j p_j$ is comparable ($0.712$ on PAI versus $0.624$ on Borg), the predicted Smith order ($\pi_j/w_j$) is far more informative on Borg than on PAI: following it directly beats WSETF on Borg ($1.311$ versus $1.864$) but underperforms WSETF on PAI ($2.258$ versus $1.864$). This contrast is not an artifact of job weights, as the same opposite effect of \emph{NoCutoff} persists under unit weights. However, when we keep the original weights and randomly permute predictions across jobs within each batch (preserving the marginal forecast distribution while breaking job-level alignment), \emph{NoCutoff} degrades sharply on both traces---jumping from $1.507$ to $3.252$ on Borg and from $2.148$ to $3.401$ on PAI---whereas the capped one-boost rule barely moves ($1.813$ to $1.874$ on Borg; $1.7381$ to $1.7383$ on PAI). Thus \emph{NoCutoff}'s gain on Borg depends entirely on accurate forecast alignment: under distribution shift or feature misalignment (modeled here by within-batch permutation), the uncapped rule suffers severe degradation on both traces, whereas the service envelope acts as a predictor-agnostic safety layer that keeps performance stable.

\paragraph{Refining to one boost: stronger worst-case bounds versus average cost.}
\label{sec:experiment-activations}
Restoring the $\beta=4$ cutoff, we next test how often the two-boost rule leaves the one-boost class $\mathcal F_3^{(1)}$ and whether doing so helps or hurts on average. Motivated by the localized-delay property in the proof of Theorem~\ref{thm:single-sharp}, let $A_j=\{i:h_j(C_i)>\min\{s_i,s_j\}\}$ be the set of jobs delayed by $j$ relative to WSETF, and define
\[
 T=\max_{j:A_j\ne\varnothing}
 \frac{\max_{i\in A_j}s_i}{\min_{i\in A_j}s_i}
\]
(with $T=1$ if every $A_j$ is empty). Because any execution in $\mathcal F_3^{(1)}$ satisfies $y_j/4<s_i<y_j$ for all $i\in A_j$, observing $T\ge 4$ certifies that the execution lies outside $\mathcal F_3^{(1)}(p,w)$ (while $T<4$ does not certify membership).

Every one-boost run satisfied $T<4$. With a second boost available under the same envelope ($L\le 4$), $709$ PAI runs and $6{,}904$ Borg runs exited $\mathcal F_3^{(1)}$ with $T\ge 4$---yet $578$ of those PAI runs and $6{,}528$ of those Borg runs achieved \emph{lower} cost than their one-boost counterparts (Figure~\ref{fig:execution-tests}(b)). Across all paired runs, allowing a second boost without any new prediction reduced the mean cost ratio by $0.046$ on PAI and $0.104$ on Borg (with central $95\%$ day-level bootstrap intervals of $[-0.053,-0.039]$ across $13$ PAI test days and $[-0.120,-0.093]$ across $6$ Borg test days), while also lowering P95 on both traces (Table~\ref{tab:lead-check}). Thus, while restricting to $\mathcal F_3^{(1)}$ strictly strengthens the worst-case guarantee, it can exclude lower-cost executions on real workloads.

\paragraph{Parameter sensitivity and numerical verification.}
Varying the two restrictions independently reinforces this trade-off. With the checkpoint fixed at $\pi_j/4$, raising the cutoff from $\pi_j$ to $4\pi_j$ (widening $\beta$ from $4$ to $16$) lowers the mean ratio from $1.738$ to $1.529$ on PAI and from $1.813$ to $1.480$ on Borg; widening further to $8\pi_j$ raises PAI slightly to $1.568$ while lowering Borg to $1.460$. Conversely, holding $\beta=4$ fixed and allowing up to four boosts per job yields means of $1.675$ (PAI) and $1.701$ (Borg), with raising the cap from four to eight changing either mean by less than $0.006$ (these sweeps did not guide parameter selection). Finally, all $31{,}700$ runs in Table~\ref{tab:lead-check} satisfied the pairwise cost identity~\eqref{eq:pairwise-cost-decomposition} exactly, an independent exact-rational simulator (Appendix~\ref{app:simulation-setup}) matched cost ratio, peak lead, and boost count across all $76$ cross-checks, and filtering out pairwise excesses below $10^{-5}\OPTW$ left the $T\ge 4$ count unchanged at $709$ on PAI and shifted it minimally from $6{,}904$ to $6{,}888$ on Borg.

\FloatBarrier

\subsection{Signed Prediction Errors Within a Fixed Execution Class}
\label{sec:signed-errors}

Even within a single execution class and with the exact optimal job ordering preserved, realized cost depends sharply on the \emph{direction} of prediction errors. To isolate this effect, we replace learned forecasts in Algorithm~\ref{alg:weighted-single-signal} with scaled predictions $\pi_j=(1+\delta)p_j$, which preserve the exact Smith ordering $\pi_j/w_j$ and give opposite signs $\pm\delta$ identical absolute error. We compare $\rho=1$ and $\rho=0.95$, setting $\alpha=1/(4\rho)$ so both configurations lie in the exact same class $\mathcal F_3^{(1)}(p,w)$ and share the same sharp worst-case bound $R_{\rm one}(4)$.

\begin{figure}[!t]
  \centering
  \includegraphics[width=\linewidth]{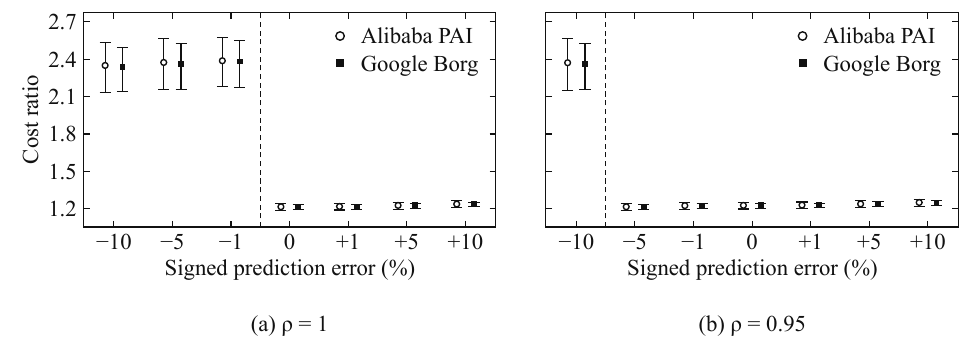}
  \caption{Asymmetric cost response to signed prediction errors under a fixed service envelope ($\beta = 4$). Cost ratios under scaled predictions $\pi_j = (1 + \delta)p_j$ (preserving the optimal Smith order) within the same one-boost class $\mathcal{F}_3^{(1)}$ ($\alpha = 1/(4\rho)$) for (a) no cutoff buffer ($\rho = 1$) and (b) a $5\%$ cutoff buffer ($\rho = 0.95$). Markers indicate batch-level means across Alibaba PAI and Google Borg, error bars span the 10th–90th percentiles, and error levels $\delta$ are spaced categorically; to the left of each vertical dashed line ($1 + \delta < \rho$), the cutoff truncates every boost prior to completion.}
  \label{fig:signed-errors}
\end{figure}

Because every job reaches its checkpoint, a boost completes its job if and only if $\pi_j/\rho\ge p_j$, i.e., $1+\delta\ge\rho$. At $\rho=1$, this creates a severe cliff at zero error (Figure~\ref{fig:signed-errors}(a)): a $1\%$ overestimate lets every boosted job finish, whereas a $1\%$ underestimate truncates every boost just before completion, forcing all jobs to finish under WSETF and causing the mean ratio to jump from $1.218$ to $2.388$ on PAI and from $1.218$ to $2.382$ on Borg. Shifting to $\rho=0.95$ absorbs underestimates up to $5\%$, lowering the $-1\%$ underestimate mean to $1.225$ on both traces---and attaining the exact class minimum $R_b^-$ on every batch at $\delta=-5\%$, where checkpoint and cutoff equal $p_j/4$ and $p_j$ (Section~\ref{sec:single-signal-guarantees})---while raising exact-prediction cost only marginally from $1.216$ to $1.227$ (Figure~\ref{fig:signed-errors}(b)). Together, these results highlight a sharp mismatch between standard symmetric ML losses (such as RMSE or MAE, which penalize $+1\%$ and $-1\%$ errors identically) and downstream scheduling cost: within the same execution class $\mathcal F_{\beta-1}^{(1)}$, worst-case robustness is fixed uniformly at $R_{\rm one}(\beta)$, whereas realized average cost depends critically on aligning prediction bias and cutoff buffers to avoid the underestimation cliff.

\section{Conclusion}
\label{sec:conclusion}
We studied learning-augmented non-clairvoyant scheduling through the lens of execution structure, lifting the analysis from individual rules to nested classes of observable service allocations ($\mathcal F_{\beta-1}^{(1)}\subseteq\mathcal F_{\beta-1}\subseteq\mathcal E_\beta$). On every weighted instance, we determined the exact minimum and supremum cost over $\mathcal E_\beta$. We showed that a single execution can simultaneously approach all individual completion-time bounds and gave a necessary and sufficient condition for attaining them exactly. Across instances, we established the sharp uniform robustness ratio $2\sqrt{\beta}$ and showed that repeated-boost schedules in $\mathcal F_{\beta-1}$ can approach this ratio arbitrarily closely. Holding $\beta$ fixed, restricting each job to at most one boost ($\mathcal F_{\beta-1}^{(1)}$) preserves the minimum cost on every instance while strictly lowering the worst-case ratio for every $\beta>1$ to an exact value $R_{\rm one}(\beta)<2\sqrt{\beta}$ saturated by the weighted single-signal rule. Because every rule enforcing these constraints inherits the corresponding guarantee automatically, execution structure decouples worst-case safety from how predictions are generated or updated. Trace-driven experiments on Alibaba PAI and Google Borg corroborate this decoupling: enforcing the envelope shields against misaligned forecasts, refining to one boost reveals a tension between worst-case safety and average-case cost, and signed-error tests expose a sharp underestimation cliff even within a fixed execution class.

Our theoretical analysis focuses on a single unit-speed machine with all jobs available at time zero and lossless preemption, and our trace simulations omit cluster placement, contention, and dynamic arrivals. Natural directions for future work include extending service-envelope analysis to online release times, parallel machines, and preemption overhead, as well as leveraging this predictor-agnostic safety layer to train runtime predictors directly for downstream scheduling cost, accounting for the asymmetric underestimation cliff observed in Section~\ref{sec:signed-errors}, without forfeiting worst-case robustness.

\section*{Acknowledgments}
We used AI tools to improve the clarity of our writing and to help
check the mathematical proofs for errors.

\clearpage

\appendix
\numberwithin{equation}{section}

\section{Omitted Proofs for Section~\ref{sec:packing}}
\label{app:packing-proofs}

This appendix provides the complete proofs of Lemma~\ref{lem:instance-sharp} and the tightness part~\eqref{eq:sharp-class} of Theorem~\ref{thm:uniform-robustness}. Recall that for a finite instance $(p,w)$, we write $s_i=p_i/w_i$, $B_i=\sum_j w_j\min\{s_j,\beta s_i\}$, $K_\beta=\sum_i w_i B_i$, $I=K_1$, and $D=\sum_i w_i p_i$.

\subsection{Proof of Lemma~\ref{lem:instance-sharp}}
\label{app:instance-sharp}

\begin{restated}{Lemma~\ref{lem:instance-sharp} (Simultaneous sharpness on a fixed instance, restated)}
Let $P=\sum_j p_j$. For every $\varepsilon>0$, there exists a single execution $S_\varepsilon\in\mathcal E_\beta(p,w)$ such that
\[
 0\le B_i-C_i(S_\varepsilon)\le\varepsilon P
 \qquad\text{for every job }i.
\]
\end{restated}

\begin{proof}
By Lemma~\ref{lem:service-integral}, summing the bounds in~\eqref{eq:completion-service} gives $C_i(S)\le B_i$ for every $S\in\mathcal E_\beta(p,w)$ and every job~$i$. If $\beta=1$, WSETF keeps all unfinished jobs at a common normalized service level, so $h_j(C_i)=\min\{s_j,s_i\}$ and hence $C_i=B_i$ for every $i$.

Assume now that $\beta>1$. Since proving the bound for a smaller tolerance automatically establishes it for any larger one, we may restrict attention to
\[
 0<\varepsilon\le 1-\frac{1}{\beta},
 \qquad\text{equivalently}\qquad
 \beta(1-\varepsilon)\ge 1.
\]
We will use the condition $\beta(1-\varepsilon)\ge 1$ below to ensure that a completing job does not violate the envelope relative to the remaining jobs. Index the jobs in Smith's order $s_1\le\cdots\le s_n$, breaking ties arbitrarily.

\emph{Step 1. Prescribing nondecreasing completion targets.}
We construct an execution in $n$ stages, finishing job~$i$ at the end of stage~$i$. Set $q_{0j}=0$ for all $j$, and prescribe the normalized service $q_{ij}$ of job~$j$ at the end of stage~$i$ ($1\le i\le n$) by
\[
 q_{ij}=
 \begin{cases}
  s_j, & j\le i,\\
  (1-\varepsilon)\min\{s_j,\beta s_i\}, & j>i.
 \end{cases}
\]
By construction, every later job $j>i$ retains at least $\varepsilon s_j$ units of normalized work (i.e., $\varepsilon p_j$ units of processing) at the end of stage~$i$. Moreover, for each fixed job~$j$, the targets are nondecreasing across stages ($q_{ij}\ge q_{i-1,j}$ for all $1\le i\le n$):
\begin{itemize}
  \item if $j<i$, then $q_{ij}=s_j=q_{i-1,j}$;
  \item if $j=i$, then $q_{ii}=s_i>(1-\varepsilon)s_i\ge q_{i-1,i}$ (strict inequality holds because $\varepsilon>0$ and $s_i>0$);
  \item if $j>i$, then $q_{ij}=(1-\varepsilon)\min\{s_j,\beta s_i\}\ge(1-\varepsilon)\min\{s_j,\beta s_{i-1}\}=q_{i-1,j}$ because $s_i\ge s_{i-1}$.
\end{itemize}

\emph{Step 2. Linearly interpolating between consecutive stages.}
Define the stage end times by the total service delivered up to each stage:
\[
 t_0=0,\qquad
 t_i=\sum_{j=1}^n w_j q_{ij}\qquad(i=1,\ldots,n).
\]
Because $q_{ij}\ge q_{i-1,j}$ for all $j$ and $q_{ii}>q_{i-1,i}$ with $w_i>0$, we have $t_i>t_{i-1}$ for every $i$. During stage~$i$, i.e., for $t\in[t_{i-1},t_i)$, assign each job~$j$ the constant processing rate
\[
 r_j(t)=\frac{w_j(q_{ij}-q_{i-1,j})}{t_i-t_{i-1}}.
\]
These rates are nonnegative and sum to $1$, so the machine never idles. By integration, each job's normalized service $h_j(t)$ varies linearly from $q_{i-1,j}$ at $t_{i-1}$ to $q_{ij}$ at $t_i$. In particular, jobs $j<i$ receive zero rate during stage~$i$, job~$i$ reaches $s_i$ precisely at $t_i$, and every job $j>i$ remains strictly below $s_j$. Thus $C_i(S_\varepsilon)=t_i$ for every $i$, even when some normalized sizes are equal.

\emph{Step 3. Verifying the service envelope via endpoint-to-interval linearity.}
During stage~$i$, the set of unfinished jobs is $\{i,\ldots,n\}$. To verify~\eqref{eq:service-envelope}, it suffices to show that
\[
 h_j(t)\le\beta h_k(t)
 \qquad\text{for all }j,k\ge i\text{ and all }t\in[t_{i-1},t_i].
\]
Because $h_j(t)-\beta h_k(t)$ is an affine function of $t$ on $[t_{i-1},t_i]$, it remains nonpositive throughout the interval if and only if it is nonpositive at both endpoints $t_{i-1}$ and $t_i$.

At the right endpoint $t_i$, we claim that every active job $j\ge i$ satisfies
\[
 (1-\varepsilon)s_i\le q_{ij}\le\beta(1-\varepsilon)s_i.
\]
Indeed, for $j>i$ we have $s_j\ge s_i$ and $\beta>1$, so $s_i\le\min\{s_j,\beta s_i\}\le\beta s_i$; multiplying by $(1-\varepsilon)$ yields the bracket. For $j=i$, we have $q_{ii}=s_i$, which lies in the bracket because $1-\varepsilon<1\le\beta(1-\varepsilon)$. Dividing the upper end of the bracket by the lower end gives $q_{ij}\le\beta q_{ik}$ for all $j,k\ge i$.

At the left endpoint $t_{i-1}$, if $i=1$ then $q_{0j}=0$ for all $j$ and the inequality holds trivially; if $i\ge 2$, the surviving jobs $j,k\ge i$ were already active at the end of stage~$i-1$, so $q_{i-1,j}\le\beta q_{i-1,k}$ holds by the right-endpoint bound of stage~$i-1$. By linearity, $h_j(t)\le\beta h_k(t)$ throughout every stage, proving $S_\varepsilon\in\mathcal E_\beta(p,w)$.

\emph{Step 4. Bounding the shortfall simultaneously for every job.}
At $C_i(S_\varepsilon)=t_i$, each job $j\le i$ satisfies $s_j\le s_i<\beta s_i$, so its contribution $w_j q_{ij}=w_j s_j$ equals its full allowance $w_j\min\{s_j,\beta s_i\}$ in $B_i$. Each later job $j>i$ receives exactly a $(1-\varepsilon)$ fraction of its allowance. Subtracting $C_i(S_\varepsilon)=\sum_j w_j q_{ij}$ from $B_i$ therefore gives
\[
 0\le B_i-C_i(S_\varepsilon)
 =\varepsilon\sum_{j>i}w_j\min\{s_j,\beta s_i\}
 \le\varepsilon\sum_{j>i}w_j s_j
 =\varepsilon\sum_{j>i}p_j
 \le\varepsilon P.
\]
This bound holds simultaneously for every $i$ in the same execution $S_\varepsilon$.
\end{proof}

\subsection{Proof of~\eqref{eq:sharp-class} in Theorem~\ref{thm:uniform-robustness}}
\label{app:floor-boost-sharpness}

\begin{restated}{Theorem~\ref{thm:uniform-robustness} (Sharp uniform robustness, tightness part restated)}
For every $\beta\ge1$, when the number of jobs is unrestricted,
\[
 \sup_{n,p,w}\ \sup_{S\in\mathcal E_\beta(p,w)}
 \frac{C(S)}{\OPTW(p,w)}
 =
 \sup_{n,p,w}\ \sup_{S\in\mathcal F_{\beta-1}(p,w)}
 \frac{C(S)}{\OPTW(p,w)}
 =2\sqrt{\beta}.
\]
Both suprema remain unchanged when all weights are one.
\end{restated}

\begin{proof}
For $\beta=1$, run WSETF on $n$ unit-weight jobs of size $1$. All jobs finish at time $n$, giving $C(S)=n^2$, whereas $\OPTW=n(n+1)/2$, so $C(S)/\OPTW=2n/(n+1)\to 2$ as $n\to\infty$.

Assume now that $\beta>1$ and write $q=\sqrt{\beta}>1$. Since $\mathcal F_{\beta-1}(p,w)\subseteq\mathcal E_\beta(p,w)$ (Lemma~\ref{lem:floor-boost-envelope}) and~\eqref{eq:floor-boost-refined} gives the upper bound $2q$, it suffices to construct a family of unit-weight instances and executions in $\mathcal F_{\beta-1}$ whose cost ratio approaches $2q$.

\emph{Proof roadmap and order of limits.}
We factor the cost ratio of our constructed execution (with cost $C_{\rm all}$) as
\[
 \frac{C_{\rm all}}{\OPTW}
 =\frac{C_{\rm all}}{K_\beta}
  \cdot\frac{K_\beta}{I}
  \cdot\frac{I}{\OPTW}.
\]
Our instance depends on three parameters: a tolerance $\delta\in(0,\beta-1)$, a number of groups $N+1$, and a scale $M\ge q^N$. We will show that
\begin{enumerate}
  \item $C_{\rm all}/K_\beta\ge 1/(1+\delta)$ uniformly in $M$ and $N$;
  \item for every fixed $(\delta,N)$, letting $M\to\infty$ drives $I/\OPTW\to 2$ and sends $K_\beta/I$ to a limit depending only on $N$;
  \item letting $N\to\infty$ drives that limit of $K_\beta/I$ to $q$.
\end{enumerate}
Taking limits in the order $M\to\infty$ (inner), then $N\to\infty$ (middle), and finally $\delta\downarrow0$ (outer) brings the product arbitrarily close to $1\cdot q\cdot 2=2\sqrt{\beta}$.

\emph{Step 1. Instance construction and repeated-boost execution in $\mathcal F_{\beta-1}$.}
Set $H_k=\beta^k=q^{2k}$ for $k=0,\ldots,N+1$. For each $k=0,\ldots,N$, form group~$k$ from $m_k=\lfloor Mq^{-k}\rfloor$ unit-weight jobs of size $p^{(k)}=(1+\delta)H_k$, as in~\eqref{eq:chain-parameters}. Since $M\ge q^N$, every group is nonempty ($m_k\ge 1$); since $0<\delta<\beta-1$, every job in group~$k$ satisfies
\[
 H_k<p^{(k)}=(1+\delta)H_k<\beta H_k=H_{k+1}.
\]

Run WSETF until all jobs reach service level $H_0=1$. We maintain the following stage invariant for $k=0,\ldots,N$: at the start of stage~$k$, the unfinished jobs are precisely groups $k,\ldots,N$, all at common service level $H_k$.
\begin{itemize}
  \item If $k<N$, keep group~$k$ at $H_k$ to anchor the floor $f(t)=H_k$, and boost every job in groups $k+1,\ldots,N$ one at a time up to $H_{k+1}$. Each boosted job starts at the floor $H_k$ and receives $H_{k+1}-H_k=(\beta-1)H_k$ additional units of service—the exact cap allowed in $\mathcal F_{\beta-1}$. None of these jobs finishes during its boost because $p^{(\ell)}\ge p^{(k+1)}>H_{k+1}$ for all $\ell>k$. Resuming WSETF serves only group~$k$ (the sole group at the floor), finishing it at $p^{(k)}<H_{k+1}$. All surviving jobs (groups $k+1,\ldots,N$) are then at $H_{k+1}$, restoring the invariant for stage~$k+1$.
  \item At stage~$N$, WSETF finishes group~$N$.
\end{itemize}
Thus the execution belongs to $\mathcal F_{\beta-1}$, and each job in group~$\ell$ receives exactly $\ell$ boosts—one before each earlier group finishes.

\emph{Step 2. Lower bound on the first factor $C_{\rm all}/K_\beta$.}
Consider any job~$i$ in group~$k$ and any job~$j$ in group~$\ell$.
\begin{itemize}
  \item If $\ell\le k$, job~$j$ finishes no later than $i$ and contributes $p^{(\ell)}=\min\{p^{(\ell)},\beta p^{(k)}\}$ to both $C_i$ and $B_i$.
  \item If $\ell>k$, job~$j$ has received $H_{k+1}$ units of service when $i$ completes. Because $p^{(\ell)}\ge p^{(k+1)}=\beta p^{(k)}=(1+\delta)H_{k+1}$, its allowance in $B_i$ is $\min\{p^{(\ell)},\beta p^{(k)}\}=(1+\delta)H_{k+1}$, so its actual contribution to $C_i$ is exactly $1/(1+\delta)$ of its allowance in $B_i$.
\end{itemize}
Summing over all $j$ and then over all $i$ yields $B_i/(1+\delta)\le C_i\le B_i$ for every $i$, and hence
\[
 \frac{1}{1+\delta}\le\frac{C_{\rm all}}{K_\beta}\le 1.
\]

\emph{Step 3. Exact algebraic expressions for $C_{\rm all}$, $I$, and $K_\beta$.}
Under WSETF alone (cost $I$), when job~$i$ in group~$k$ completes, every job~$j$ in group~$\ell>k$ has received $p^{(k)}$ units of service. In our execution, job~$j$ has instead received $H_{k+1}$, an excess of $H_{k+1}-p^{(k)}=(\beta-1-\delta)H_k$, while all jobs in groups $0,\ldots,k$ have received the same total service as under WSETF. Summing over all $m_km_\ell$ ordered pairs with $0\le k<\ell\le N$ yields~\eqref{eq:chain-all}.

Next, define
\[
 X=\sum_{0\le k<\ell\le N}m_km_\ell H_k,
 \qquad
 Y=\sum_{k=0}^N m_k^2 H_k.
\]
Splitting $I=\sum_{i,j}\min\{p_i,p_j\}$ into diagonal pairs ($\ell=k$, contributing $p^{(k)}$ each) and off-diagonal pairs ($\ell>k$ and $\ell<k$, contributing $2p^{(k)}$ per unordered pair across the two directions) gives
\[
 I=\sum_{k=0}^N m_k^2 p^{(k)}+2\sum_{0\le k<\ell\le N}m_km_\ell p^{(k)}
  =(1+\delta)(Y+2X).
\]
In $K_\beta=\sum_{i,j}\min\{p_j,\beta p_i\}$, every pair with $k<\ell$ has $p^{(\ell)}\ge\beta p^{(k)}$, so the contribution of the later job to the earlier job's bound increases from $p^{(k)}$ to $\beta p^{(k)}$ (an increment of $(\beta-1)p^{(k)}$), while all other pairs remain unchanged:
\[
 K_\beta=I+(\beta-1)(1+\delta)X.
\]

\emph{Step 4. Evaluating the limits $M\to\infty$, $N\to\infty$, and $\delta\downarrow 0$.}
Fix $N$ and $\delta$, and let $M\to\infty$. Since $m_k/M\to q^{-k}$ and $H_k=q^{2k}$, we have $m_k^2 H_k/M^2\to 1$ and $m_km_\ell H_k/M^2\to q^{k-\ell}$. Hence
\[
 \lim_{M\to\infty}\frac{Y}{M^2}=N+1,
 \qquad
 \lim_{M\to\infty}\frac{X}{M^2}=\sum_{0\le k<\ell\le N}q^{k-\ell}.
\]
In particular, $I=\Theta(M^2)$, whereas $D=\sum_{k=0}^N m_k p^{(k)}=O(M)$ grows only linearly in $M$. Therefore,
\[
 \lim_{M\to\infty}\frac{I}{\OPTW}
 =\lim_{M\to\infty}\frac{2I}{I+D}=2.
\]

For $K_\beta/I$, group the terms in $\sum_{0\le k<\ell\le N}q^{k-\ell}$ by the index gap $d=\ell-k\in\{1,\ldots,N\}$. Since exactly $N+1-d$ pairs have gap $d$,
\[
 \lim_{M\to\infty}\frac{X}{Y}
 =\frac{1}{N+1}\sum_{d=1}^N(N+1-d)q^{-d}
 =\sum_{d=1}^N\left(1-\frac{d}{N+1}\right)q^{-d}.
\]
Because $0\le(1-\frac{d}{N+1})q^{-d}\le q^{-d}$ and $\sum_{d=1}^\infty q^{-d}=1/(q-1)<\infty$, dominated convergence (or direct tail bounding) as $N\to\infty$ gives
\[
 \lim_{N\to\infty}\lim_{M\to\infty}\frac{X}{Y}
 =\sum_{d=1}^\infty q^{-d}=\frac{1}{q-1}.
\]
Substituting this limit into $K_\beta/I=1+(\beta-1)\frac{X/Y}{1+2X/Y}$ and factoring $\beta-1=q^2-1=(q-1)(q+1)$ yields
\[
 \lim_{N\to\infty}\lim_{M\to\infty}\frac{K_\beta}{I}
 =1+(\beta-1)\frac{1/(q-1)}{1+2/(q-1)}
 =1+\frac{(q-1)(q+1)}{q+1}
 =q.
\]
Finally, given any target accuracy, choose $\delta>0$ small enough that $1/(1+\delta)$ is close to $1$, then $N$ large enough that $\lim_{M\to\infty}K_\beta/I$ is close to $q$, and finally $M\ge q^N$ large enough that both $K_\beta/I$ and $I/\OPTW$ approach their $M\to\infty$ limits. Each resulting instance is finite, uses unit weights, and lies in $\mathcal F_{\beta-1}\subseteq\mathcal E_\beta$, establishing both equalities in~\eqref{eq:sharp-class}.
\end{proof}

\section{Omitted Proofs for Section~\ref{sec:consequences}}
\label{app:boost-proofs}

This appendix establishes the exact worst-case ratio of the one-boost class and the single-signal rule (Appendices~\ref{app:one-scale}--\ref{app:finite-spectrum}) and proves the sharpness of the deferred-activation rule under repeated signals (Appendix~\ref{app:multiple-signals}).

Throughout Appendices~\ref{app:one-scale}--\ref{app:finite-spectrum}, let $\beta>1$, $q=\sqrt{\beta}>1$, and $r=1/q\in(0,1)$. For a finitely supported real sequence $z$ on $\mathbb Z$, define the quadratic forms
\[
 A(z)=\sum_i z_i z_{i+1},\qquad D_r(z)=\sum_{i,j}r^{|i-j|}z_i z_j,
\]
and write $Q_r(z)=A(z)/D_r(z)$ for $z\in\mathcal Z$, where $\mathcal Z$ is the set of nonzero, nonnegative, finitely supported sequences on $\mathbb Z$, with $L(r)=\sup_{z\in\mathcal Z}Q_r(z)$ as in~\eqref{eq:adjacent-quotient}. Lemma~\ref{lem:closed-form} in Appendix~\ref{app:closed-form} proves that $D_r(z)>0$ for every nonzero finitely supported real sequence.

\subsection{Reduction to Adjacent Service Levels}
\label{app:one-scale}

\begin{lemma}[An upper bound on the overlap integral]
\label{lem:one-grid}
Let $s_i,w_i>0$ and $0\le y_i\le s_i$ for every job~$i$. With $F_s,F_y$ as in Section~\ref{sec:single-sharp},
\[
 E=\int_0^\infty F_s(x)F_y(\beta x)\,dx
 \le(q-r)L(r) I,\qquad I=\sum_{i,j}w_iw_j\min\{s_i,s_j\}.
\]
\end{lemma}

\begin{proof}
\emph{Proof roadmap.}
We slice the positive real line into geometric grids $\{u\beta^k\}_{k\in\mathbb Z}$ averaged over $u\in[1,\beta)$, expressing both $E$ (Step~1) and $I$ (Step~2) as integrals over the same grids. On each grid, a job of size in level~$\ell$ may boost to any lower level $k<\ell$; Step~3 iteratively shortens the grid—without decreasing the ratio—until every level pairs only with its immediate predecessor $\ell-1$. Step~4 rescales the resulting adjacent-level quotient into $Q_r(z)\le L(r)$ and integrates over $u$.

\emph{Step 1. Discretizing $E$ on geometric grids.}
For each $u\in[1,\beta)$, partition $(0,\infty)$ into disjoint intervals $[u\beta^k,u\beta^{k+1})$ indexed by $k\in\mathbb Z$, and record the total weight of job sizes and boost endpoints in each interval:
\[
 m_k(u)=\sum_{i:\,u\beta^k\le s_i<u\beta^{k+1}}w_i,\qquad
 b_k(u)=\sum_{j:\,u\beta^k\le y_j<u\beta^{k+1}}w_j.
\]
Zero endpoints belong to no interval, and for each fixed $u$ both sequences have finite support. We suppress the argument $u$ when the grid is fixed.

Recall from Section~\ref{sec:single-sharp} that $F_a(x)=\sum_i w_i\mathbf 1\{x/\beta\le a_i<x\}$. Substituting $x=u\beta^{k+1}$ gives $F_s(x)=m_k$, $F_y(\beta x)=b_{k+1}$, and $dx=\beta^{k+1}\,du$. As $(u,k)$ ranges over $[1,\beta)\times\mathbb Z$, the variable $x=u\beta^{k+1}$ covers $(0,\infty)$ exactly once, so
\[
 E=\int_1^\beta\sum_{k\in\mathbb Z}\beta^{k+1} m_k b_{k+1}\,du
  =\beta\int_1^\beta\sum_{k\in\mathbb Z}\beta^k m_k b_{k+1}\,du.
\]
Every job~$j$ with endpoint $y_j$ in interval $k+1$ has size $s_j\ge y_j$, so its size lies in some interval $\ell\ge k+1$ (hence $k<\ell$). Because each job has only one boost endpoint, its unit-weight contribution $\beta^k m_k$ to the inner sum is at most $\max_{k<\ell}\beta^k m_k$ (interpreted as $0$ if no lower level is nonempty). Summing over size intervals~$\ell$ gives
\begin{equation}
 E\le\beta\int_1^\beta \mathcal J(m(u))\,du,\qquad
 \mathcal J(m)=\sum_\ell m_\ell\max_{k<\ell}\beta^k m_k.
 \label{eq:one-grid-extra}
\end{equation}

\emph{Step 2. Expressing $I$ on the same grids.}
In~\eqref{eq:tail-square}, replacing $W(x)=\sum_{i:s_i>x}w_i$ by $\sum_{i:s_i\ge x}w_i$ changes the integrand at only finitely many points. At $x=u\beta^k$ this sum equals $\sum_{\ell\ge k}m_\ell$, and $dx=\beta^k\,du$. Thus
\[
 I=\int_1^\beta\sum_{k\in\mathbb Z}\beta^k
 \left(\sum_{\ell\ge k}m_\ell\right)^2du.
\]
Expanding the square, the cross term $m_i m_j$ appears for every $k\le\min\{i,j\}$. Summing the geometric series over $k\le\min\{i,j\}$ yields
\[
 \sum_{k=-\infty}^{\min\{i,j\}}\beta^k
 =\beta^{\min\{i,j\}}\sum_{t=0}^\infty \beta^{-t}
 =\frac{\beta}{\beta-1}\beta^{\min\{i,j\}}.
\]
Since all summands are nonnegative, interchanging sums and integrals gives
\begin{equation}
 I=\frac{\beta}{\beta-1}\int_1^\beta\mathcal I(m(u))\,du,\qquad
 \mathcal I(m)=\sum_{i,j}m_im_j\beta^{\min\{i,j\}}.
 \label{eq:one-grid-base}
\end{equation}
Comparing~\eqref{eq:one-grid-extra} and~\eqref{eq:one-grid-base}, it suffices to prove $(\beta-1)\mathcal J(m)/\mathcal I(m)\le(q-r)L(r)$ pointwise for every grid~$u$.

\emph{Step 3. Shortening the grid until all maximizing predecessors are adjacent.}
Shifting all indices by a constant multiplies $\mathcal J(m)$ and $\mathcal I(m)$ by the same power of $\beta$, so we may assume the support of $m$ lies in $\{0,\ldots,N\}$ with $m_0,m_N>0$. If $N=0$, then $\mathcal J(m)=0$ and the bound is trivial. Otherwise, for each $j\in\{1,\ldots,N\}$, pick a maximizing predecessor $p(j)\in\{0,\ldots,j-1\}$ attaining $\max_{i<j}\beta^i m_i$, so that
\[
 \mathcal J(m)=\sum_{j=1}^N m_j\beta^{p(j)}m_{p(j)}.
\]
If every index in $\{0,\ldots,N-1\}$ is chosen as $p(j)$ for some $j$, then the $N$ values $p(1),\ldots,p(N)$ must be a permutation of $\{0,\ldots,N-1\}$ with $p(j)<j$; induction from $p(1)=0$ forces $p(j)=j-1$ for all $j$, so all interactions are already adjacent.

Otherwise, some index $k\in\{1,\ldots,N-1\}$ is never chosen ($k\ge 1$ since $p(1)=0$). Geometrically, level~$k$ is unused as a predecessor; we can shorten the grid either by discarding everything at or below $k$ (keeping only the upper tail), or by collapsing level~$k+1$ down onto level~$k$. Write $\mathcal J=\mathcal J(m)$, $\mathcal I=\mathcal I(m)$, and isolate the upper-tail contributions above $k$:
\[
 \mathcal J_+=\sum_{j:\,p(j)>k}m_j\beta^{p(j)}m_{p(j)},\qquad
 \mathcal I_+=\sum_{i,j>k}m_im_j\beta^{\min\{i,j\}}>0
\]
(where $\mathcal I_+>0$ since $m_N>0$). We consider two exhaustive cases:
\begin{itemize}
  \item \emph{Case 1: $\mathcal J_+/\mathcal I_+\ge\mathcal J/\mathcal I$ (keep the upper tail).}
  Discard all levels $0,\ldots,k$ and retain only $m_{k+1},\ldots,m_N$. The new denominator is $\mathcal I_+$, and every term in $\mathcal J_+$ remains an admissible choice on the retained levels, so the new numerator is at least $\mathcal J_+$. Thus the ratio does not decrease, while the number of levels strictly shrinks.

  \item \emph{Case 2: $\mathcal J_+/\mathcal I_+<\mathcal J/\mathcal I$ (collapse level $k+1$ onto level $k$).}
  Shift every level above $k$ down by one and merge the weights that meet at $k$:
  \[
   \phi(i)=i-\mathbf 1\{i>k\},\qquad
   \widetilde m_t=\sum_{i:\,\phi(i)=t}m_i.
  \]
  In $\mathcal I(\widetilde m)=\sum_{i,j}m_i m_j\beta^{\min\{\phi(i),\phi(j)\}}$, a term shrinks by a factor $\beta^{-1}$ if and only if both $i>k$ and $j>k$, while all other terms are unchanged. Setting $\tau=1-\beta^{-1}\in(0,1)$, we obtain the exact identity
  \[
   \mathcal I(\widetilde m)=\mathcal I-\tau\mathcal I_+.
  \]
  For the numerator, the only pair merged by $\phi$ is $\{k,k+1\}$. Since $p(j)\ne k$ for every $j$, we still have $\phi(p(j))<\phi(j)$ for every $j$, and clearly $\widetilde m_{\phi(p(j))}\ge m_{p(j)}$. Evaluating each level's maximum at the feasible choice $i=\phi(p(j))$ gives
  \[
   \mathcal J(\widetilde m)
   =\sum_{j=1}^N m_j\max_{i<\phi(j)}\beta^i\widetilde m_i
   \ge\sum_{j=1}^N m_j\beta^{\phi(p(j))}m_{p(j)}
   =\mathcal J-\tau\mathcal J_+,
  \]
  because $\beta^{\phi(p(j))}$ shrinks by $\beta^{-1}$ precisely when $p(j)>k$. Since $\mathcal J_+\mathcal I<\mathcal J\mathcal I_+$ and $\mathcal I-\tau\mathcal I_+>0$, the mediant inequality yields
  \[
   \frac{\mathcal J(\widetilde m)}{\mathcal I(\widetilde m)}
   \ge\frac{\mathcal J-\tau\mathcal J_+}{\mathcal I-\tau\mathcal I_+}
   =\frac{\mathcal J}{\mathcal I}
    +\frac{\tau(\mathcal J\mathcal I_+-\mathcal J_+\mathcal I)}{\mathcal I(\mathcal I-\tau\mathcal I_+)}
   >\frac{\mathcal J}{\mathcal I}.
  \]
\end{itemize}
Each step strictly reduces the span $N$ without decreasing $\mathcal J/\mathcal I$. After finitely many steps, every maximizing predecessor is adjacent ($p(j)=j-1$).

\emph{Step 4. Rescaling to $Q_r(z)$ and integrating.}
Relabel the final levels as $0,\ldots,N$, keep the symbol $m$ for their weights, and set $z_i=q^i m_i$. Using $\beta=q^2$, $r=1/q$, and $(\beta-1)/q=q-r$, we have
\begin{align*}
 (\beta-1)\mathcal J(m)
 &=(\beta-1)\sum_{i=0}^{N-1}q^{2i} m_i m_{i+1}
 =\frac{\beta-1}{q}\sum_{i=0}^{N-1}z_i z_{i+1}
 =(q-r)A(z),\\
 \mathcal I(m)
 &=\sum_{i,j=0}^N q^{2\min\{i,j\}-i-j}z_i z_j
 =\sum_{i,j=0}^N r^{|i-j|}z_i z_j
 =D_r(z).
\end{align*}
Since Step~3 never decreases $\mathcal J/\mathcal I$, the original grid satisfies $(\beta-1)\mathcal J(m(u))/\mathcal I(m(u))\le(q-r)Q_r(z)\le(q-r)L(r)$ for every $u\in[1,\beta)$. Substituting into~\eqref{eq:one-grid-extra} and~\eqref{eq:one-grid-base} gives
\[
 E\le\beta\cdot\frac{q-r}{\beta-1}L(r)\int_1^\beta\mathcal I(m(u))\,du
  =(q-r)L(r)I.
\]
\end{proof}

\subsection{Proof of Proposition~\ref{prop:one-scale}}
\label{app:prop-one-scale}

\begin{restated}{Proposition~\ref{prop:one-scale} (Exact robustness of the one-boost class and the single-signal rule, restated)}
For $\alpha,\rho\in(0,1]$ with $\beta=1/(\alpha\rho)>1$,
\[
 R_{\rm SS}^{1}(\alpha,\rho)=R_{\rm SS}^{w}(\alpha,\rho)
 =R_{\rm one}(\beta)=2+2(q-r)L(r).
\]
\end{restated}

\begin{proof}
\emph{Step 1. Upper bound for the entire one-boost class.}
Combining $C(S)\le I+E$ from the proof of Theorem~\ref{thm:single-sharp}, Lemma~\ref{lem:one-grid} ($E\le(q-r)L(r)I$), and $\OPTW\ge I/2$ gives
\[
 R_{\rm SS}^{1}(\alpha,\rho)\le R_{\rm SS}^{w}(\alpha,\rho)
 \le R_{\rm one}(\beta)\le 2+2(q-r)L(r),
\]
where the first inequality holds because unit weights are a special case of positive weights, and the second follows from Proposition~\ref{prop:membership}.

\emph{Step 2. Unit-weight single-signal construction.}
We adapt the geometric instance of Section~\ref{sec:floor-boost-sharpness} so that each group delays only its immediate predecessor. Fix an integer $N\ge0$ and $0<\delta<\beta-1$. For $k=0,\ldots,N$, set $H_k=\beta^k$ and create $n_k\ge1$ unit-weight jobs with true size and prediction
\[
 p^{(k)}=(1+\delta)H_k,\qquad \pi^{(k)}=\rho H_k.
\]
Under Algorithm~\ref{alg:weighted-single-signal}, each job in group~$k$ signals once at checkpoint $\alpha\pi^{(k)}=\alpha\rho H_k=H_k/\beta$ and stops its boost at cutoff $\pi^{(k)}/\rho=H_k$. Because $p^{(k)}=(1+\delta)H_k>H_k$, no job finishes during its boost.

Initially, WSETF raises all jobs to $1/\beta$, where group~$0$ signals and boosts one job at a time to $H_0=1$; WSETF then brings groups $1,\ldots,N$ up to $H_0=1$. By induction on $k=0,\ldots,N-1$, when groups $k,\ldots,N$ sit at floor $H_k$ with group~$k$ having already used its signals:
\begin{itemize}
  \item only group~$k+1$ has checkpoint $H_{k+1}/\beta=H_k$, so only group~$k+1$ signals and boosts to $H_{k+1}$ while group~$k$ anchors the floor at $H_k$;
  \item WSETF then serves group~$k$ together with groups $k+2,\ldots,N$ (all at $H_k$); group~$k$ completes at $(1+\delta)H_k<H_{k+1}$ before any job in groups $k+2,\ldots,N$ reaches its checkpoint;
  \item WSETF advances groups $k+2,\ldots,N$ to $H_{k+1}$, restoring the starting condition for stage~$k+1$.
\end{itemize}
Finally, WSETF finishes group~$N$. When group~$k<N$ completes, only group~$k+1$ has received more service than under WSETF alone—specifically, $H_{k+1}-p^{(k)}=(\beta-1-\delta)H_k$ extra units per job. Summing over all $n_k n_{k+1}$ pairs between adjacent groups yields~\eqref{eq:chain-next}.

\emph{Step 3. Matching $2+2(q-r)Q_r(z)$ for any strictly positive sequence $z$.}
Fix any sequence $z$ that is strictly positive on $\{0,\ldots,N\}$ and zero elsewhere. Because $z_k>0$ for every $k\in\{0,\ldots,N\}$, setting $n_k=\lfloor Mq^{-k}z_k\rfloor$ guarantees $n_k\ge1$ for all sufficiently large $M$. As $M\to\infty$, we have $n_k/M\to q^{-k}z_k$ and $H_k=q^{2k}$, so
\[
 \frac{1}{M^2}\sum_{k=0}^{N-1}n_kn_{k+1}H_k
 \longrightarrow \sum_{k=0}^{N-1}q^{-k}z_k\,q^{-(k+1)}z_{k+1}\,q^{2k}
 =\frac{1}{q}\sum_{k=0}^{N-1}z_k z_{k+1}
 =\frac{A(z)}{q}.
\]
Similarly, grouping $I=\sum_{i,j}\min\{p_i,p_j\}$ by groups and using $2\min\{k,\ell\}-k-\ell=-|k-\ell|$ gives
\[
 \frac{I}{M^2}=(1+\delta)\sum_{k,\ell=0}^N
 \frac{n_kn_\ell}{M^2}\beta^{\min\{k,\ell\}}
 \longrightarrow (1+\delta)\sum_{k,\ell=0}^N z_k z_\ell r^{|k-\ell|}
 =(1+\delta)D_r(z).
\]
Meanwhile, $D=\sum_{k=0}^N n_k p^{(k)}=O(M)$, so $D/M^2\to 0$. Dividing~\eqref{eq:chain-next} by $\OPTW=(I+D)/2$ yields
\[
 \lim_{M\to\infty}\frac{C_{\rm next}}{\OPTW}
 =2+\frac{2(\beta-1-\delta)}{q(1+\delta)}\frac{A(z)}{D_r(z)}
 =2+\frac{2(\beta-1-\delta)}{q(1+\delta)}Q_r(z).
\]
Letting $\delta\downarrow0$ and using $(\beta-1)/q=q-r$ gives
\begin{equation}
 \lim_{\delta\downarrow0}\lim_{M\to\infty}
 \frac{C_{\rm next}}{\OPTW}=2+2(q-r)Q_r(z).
 \label{eq:one-chain-limit}
\end{equation}

\emph{Step 4. Extending to arbitrary $z\in\mathcal Z$.}
For any $z\in\mathcal Z$, shifting indices leaves $Q_r(z)$ unchanged, so we may assume its support lies in $\{0,\ldots,N\}$. To handle any zero entries inside $\{0,\ldots,N\}$, replace each zero entry by $\eta>0$ to obtain a strictly positive vector $z^{(\eta)}$. Step~3 gives $R_{\rm SS}^{1}(\alpha,\rho)\ge 2+2(q-r)Q_r(z^{(\eta)})$ for every $\eta>0$. Because $D_r(z)>0$ (Lemma~\ref{lem:closed-form}), $Q_r(z^{(\eta)})\to Q_r(z)$ as $\eta\downarrow0$. Taking the supremum over $z\in\mathcal Z$ gives $R_{\rm SS}^{1}(\alpha,\rho)\ge 2+2(q-r)L(r)$, matching Step~1.
\end{proof}

\subsection{A Closed Form for Large Envelope Parameters}
\label{app:closed-form}

\begin{lemma}[Closed form of $L(r)$ for $0<r\le 2-\sqrt3$]
\label{lem:closed-form}
For every $0<r<1$ and every nonzero finitely supported real sequence $z$ on $\mathbb Z$, we have $D_r(z)>0$ and
\begin{equation}
 Q_r(z)=\frac{2r}{1-r^2}
 \left(c_0^2-\frac{\|Hg-c_0g\|_2^2}{\|g\|_2^2}\right),
 \label{eq:spectral-residual}
\end{equation}
where $g_i=\sum_{j\ge i}r^{j-i}z_j$, $(Hg)_i=(g_{i-1}+g_{i+1})/2$, and $c_0=(1+r^2)/(4r)$. In particular, when $0<r\le2-\sqrt3$, we have $L(r)=(1-r)/(1+r)$, and hence $R_{\rm one}(\beta)=2q-2+2/q$ for $q\ge 2+\sqrt3$.
\end{lemma}

\begin{proof}
Fix $0<r<1$ and a nonzero finitely supported real sequence $z$. To diagonalize the Toeplitz denominator $D_r(z)=\sum_{j,k}r^{|j-k|}z_j z_k$, introduce the geometric-decay transform $g_i=\sum_{j\ge i}r^{j-i}z_j$. Since $z$ is finitely supported, $g_i=0$ for all sufficiently large $i$ and $g_i$ decays geometrically as $i\to-\infty$, so $g\in\ell^2(\mathbb Z)$. Moreover, $z_i=g_i-rg_{i+1}$ for every $i$, which implies $g\ne0$ whenever $z\ne0$.

Expanding $\|g\|_2^2=\sum_i g_i^2$ and summing the geometric series over $i\le\min\{j,k\}$ gives
\[
 (1-r^2)\|g\|_2^2
 =\sum_{j,k}z_j z_k(1-r^2)\sum_{i\le\min\{j,k\}}r^{j+k-2i}
 =\sum_{j,k}z_j z_k\,r^{j+k-2\min\{j,k\}}
 =\sum_{j,k}r^{|j-k|}z_j z_k
 =D_r(z).
\]
Since $g\ne0$ and $1-r^2>0$, it follows immediately that $D_r(z)>0$.

For the numerator $A(z)=\sum_i z_i z_{i+1}$, substitute $z_i=g_i-rg_{i+1}$ and shift indices:
\begin{align*}
 A(z)
 &=\sum_i(g_i-rg_{i+1})(g_{i+1}-rg_{i+2})\\
 &=\sum_i g_i g_{i+1}
  -r\sum_i g_i g_{i+2}
  -r\sum_i g_{i+1}^2
  +r^2\sum_i g_{i+1}g_{i+2}\\
 &=(1+r^2)\sum_i g_i g_{i+1}
  -r\sum_i(g_i^2+g_i g_{i+2}).
\end{align*}
Observe that $\langle g,Hg\rangle=\frac12\sum_i g_i(g_{i-1}+g_{i+1})=\sum_i g_i g_{i+1}$ and
\[
 2\|Hg\|_2^2
 =\frac12\sum_i(g_{i-1}+g_{i+1})^2
 =\frac12\sum_i(g_{i-1}^2+g_{i+1}^2+2g_{i-1}g_{i+1})
 =\sum_i(g_i^2+g_i g_{i+2}).
\]
Completing the square using $4rc_0=1+r^2$ therefore gives
\[
 A(z)=(1+r^2)\langle g,Hg\rangle-2r\|Hg\|_2^2
     =2r\bigl(2c_0\langle g,Hg\rangle-\|Hg\|_2^2\bigr)
     =2r\bigl(c_0^2\|g\|_2^2-\|Hg-c_0g\|_2^2\bigr).
\]
Dividing by $D_r(z)=(1-r^2)\|g\|_2^2$ yields~\eqref{eq:spectral-residual}.

When $0<r\le 2-\sqrt3$, we have $1+r^2\ge 4r$ and hence $c_0=(1+r^2)/(4r)\ge 1$. Because both shifts in $H$ are isometries on $\ell^2(\mathbb Z)$, the triangle inequality gives $\|Hg\|_2\le\|g\|_2$, and therefore
\[
 \|Hg-c_0g\|_2\ge c_0\|g\|_2-\|Hg\|_2\ge(c_0-1)\|g\|_2.
\]
Substituting this lower bound into~\eqref{eq:spectral-residual} gives
\[
 Q_r(z)\le\frac{2r}{1-r^2}\bigl(c_0^2-(c_0-1)^2\bigr)
 =\frac{2r(2c_0-1)}{1-r^2}
 =\frac{1+r^2-2r}{1-r^2}
 =\frac{1-r}{1+r}.
\]
Taking the supremum over $z\in\mathcal Z$ and combining with the matching lower bound in~\eqref{eq:one-long-block} proves $L(r)=(1-r)/(1+r)$, which yields~\eqref{eq:single-exact} via Proposition~\ref{prop:one-scale}.
\end{proof}

\subsection{A Finite Eigenvalue Formula for the Remaining Parameters}
\label{app:finite-spectrum}

When $2-\sqrt3<r<1$, we have $1/2<c_0<1$, so the triangle inequality $\|Hg\|_2\le\|g\|_2$ no longer forces $\|Hg-c_0g\|_2$ away from zero. Instead, we exploit the nonnegativity constraint $z\ge0$ to bound the dimension of any maximizing block.

\begin{proposition}[Finite eigenvalue formula]
\label{prop:finite-spectrum}
Let $2-\sqrt3<r<1$ and define
\[
 c_0=\frac{1+r^2}{4r},\qquad
 \omega=\arccos c_0,\qquad
 k=\left\lfloor\frac{\pi}{\omega}+\frac12\right\rfloor,\qquad
 L_{\max}=\lfloor2\pi k^2\rfloor.
\]
For $n\ge1$, let $(P_n)_{ij}=\tfrac12\mathbf 1\{|i-j|=1\}$ and $(T_n)_{ij}=r^{|i-j|}$. Let $\lambda_n$ be the largest generalized eigenvalue of $P_n v=\lambda T_n v$. Then
\[
 L(r)=\max\bigl\{\lambda_n:1\le n\le L_{\max},\
 P_n v=\lambda_n T_n v\ \text{for some }v\in(0,\infty)^n\bigr\}.
\]
Here $n$ counts service levels. The dimension bound is finite for each fixed $r$.
\end{proposition}

\begin{proof}
\emph{Proof roadmap.}
The proof proceeds in four steps:
\begin{enumerate}
  \item \emph{Block reduction:} any nonnegative maximizer on a finite interval decomposes into a strictly positive block, which must be a positive generalized eigenvector of $(P_n,T_n)$ attaining the unconstrained maximum $\lambda_n$.
  \item \emph{Residual barrier for nonnegative vectors:} any nonnegative $z\ge0$ (hence $g\ge0$) cannot oscillate at frequency $\omega=\arccos c_0$, forcing a uniform lower bound $\|Hg-c_0g\|_2/\|g\|_2\ge 1/(2k^2)$.
  \item \emph{Breaking the barrier with sign-changing vectors:} whenever $n>L_{\max}$, an explicit sign-changing real vector modulated at frequency $\omega$ achieves a residual strictly below $1/(2k^2)$, so by~\eqref{eq:spectral-residual} its quotient strictly exceeds that of every nonnegative vector of length $n$. Hence no strictly positive vector can attain $\lambda_n$ for $n>L_{\max}$.
  \item \emph{Finite maximization:} combining Steps~1--3 restricts the supremum $L(r)$ to positive eigenvectors of dimension $n\le L_{\max}$.
\end{enumerate}

\emph{Step 1. Reduce to a strictly positive generalized eigenvector.}
For a vector $z\in\mathbb R^n$ extended by zero, $A(z)=z^\top P_nz$ and $D_r(z)=z^\top T_nz$. By Lemma~\ref{lem:closed-form}, $T_n$ is positive definite, so $Q_r$ is continuous on the compact set $\{z\in\mathbb R_{\ge0}^n:\|z\|_2=1\}$ and attains its maximum there.

Split the support of a maximizer into maximal consecutive blocks of positive entries. Because zeros separate distinct blocks, the numerator $A(z)$ is the exact sum of the block numerators, while the denominator $D_r(z)$ is at least the sum of the block denominators (all cross-block terms are nonnegative). Thus at least one block has quotient no smaller than the original vector. Padding this block with zeros gives an admissible vector in $\mathbb R_{\ge0}^n$, so the block attains the same maximum and is also a maximizer among nonnegative vectors of its own length.

Let $n$ be the length of this strictly positive block $z\in(0,\infty)^n$, and set $\lambda=Q_r(z)$. For any real vector $x\in\mathbb R^n$, $z+tx$ remains strictly positive for all sufficiently small $|t|$. By maximality and homogeneity,
\[
 (z+tx)^\top(P_n-\lambda T_n)(z+tx)
 =2t\,x^\top(P_n-\lambda T_n)z+t^2x^\top(P_n-\lambda T_n)x\le 0.
\]
Since this holds for both signs of small $t$, the linear coefficient must vanish for every $x$, giving $P_nz=\lambda T_nz$. The quadratic term must then be nonpositive for every $x\in\mathbb R^n$, so $Q_r(x)\le\lambda$ for every nonzero real vector $x$. Hence $\lambda=\lambda_n$.

\emph{Step 2. Lower bound on the residual for nonnegative vectors.}
Let $z\in\mathcal Z$ be any nonnegative sequence and let $g_i=\sum_{j\ge i}r^{j-i}z_j\ge0$ be its transform from Lemma~\ref{lem:closed-form}. Define the residual $V=Hg-c_0g$ and the autocorrelations
\[
 S_d=\sum_i g_i g_{i+d}\ge0,
 \qquad
 e_d=\sum_i g_i V_{i+d}
 \qquad(d\in\mathbb Z).
\]
Note that $S_0=\|g\|_2^2$, $S_{-d}=S_d$, and $|e_d|\le\|g\|_2\|V\|_2$ by Cauchy--Schwarz. Expanding $V_{i+d}=\frac12(g_{i+d-1}+g_{i+d+1})-c_0g_{i+d}$ gives the second-order recurrence
\[
 2e_d=S_{d-1}+S_{d+1}-2c_0 S_d.
\]
If $V$ were identically zero, the recurrence with $c_0=\cos\omega$ and $S_{-1}=S_1$ would force $S_d=S_0\cos(d\omega)$, which becomes negative around $d\approx\pi/\omega$—contradicting $S_d\ge0$. To quantify this discrepancy, set $a_d=S_d-S_0\cos(d\omega)$. Then $a_0=0$, $a_1=e_0$ (from $d=0$), and by the cosine identity $\cos((d+1)\omega)+\cos((d-1)\omega)=2c_0\cos(d\omega)$,
\[
 a_{d+1}=2c_0 a_d-a_{d-1}+2e_d\qquad(d\ge1).
\]
Let $u_j=\sin(j\omega)/\sin\omega$, which satisfies $u_0=0$, $u_1=1$, and $u_{j+1}=2c_0 u_j-u_{j-1}$. Induction on $d$ shows that
\[
 a_d=u_d e_0+2\sum_{j=1}^{d-1}u_{d-j}e_j\qquad(d\ge1),
\]
since it holds at $d=1$ ($a_1=e_0$) and substituting the formulas for $a_d$ and $a_{d-1}$ into the recurrence advances each $u$-index by $1$ and appends $2u_1 e_d=2e_d$.

Because $|\sin((j+1)\omega)|=|\sin(j\omega)\cos\omega+\cos(j\omega)\sin\omega|\le|\sin(j\omega)|+\sin\omega$, induction gives $|u_j|\le j$. Applying $|e_j|\le\|g\|_2\|V\|_2$ at $d=k$ yields
\[
 |a_k|\le\left(k+2\sum_{j=1}^{k-1}(k-j)\right)\|g\|_2\|V\|_2
       =k^2\|g\|_2\|V\|_2.
\]
On the other hand, since $2-\sqrt3<r<1$, we have $1/2<c_0<1$ and thus $\omega=\arccos c_0\in(0,\pi/3)$. By definition of $k=\lfloor\pi/\omega+1/2\rfloor$, we have $|k-\pi/\omega|\le 1/2$, so
\[
 |k\omega-\pi|\le\frac{\omega}{2}<\frac{\pi}{6}
 \quad\Longrightarrow\quad
 k\omega\in\left(\frac{5\pi}{6},\,\frac{7\pi}{6}\right)
 \quad\Longrightarrow\quad
 \cos(k\omega)<-\frac{\sqrt3}{2}<-\frac12.
\]
Since $S_k\ge0$, it follows that $a_k=S_k-S_0\cos(k\omega)\ge S_0/2=\|g\|_2^2/2$. Combining the upper and lower bounds on $a_k$ gives
\begin{equation}
 \frac{\|Hg-c_0g\|_2}{\|g\|_2}\ge\frac{1}{2k^2}.
 \label{eq:positive-residual}
\end{equation}

\emph{Step 3. Constructing a sign-changing real vector with smaller residual for $n>L_{\max}$.}
Suppose $n>L_{\max}=\lfloor 2\pi k^2\rfloor$, so $n>2\pi k^2$. Define a discrete sine envelope $b_j=\sin(\pi j/n)$ for $1\le j\le n-1$ and $b_j=0$ elsewhere (note that $b_0=b_n=0$). Set the complex modulated sequence $g_j=e^{\mathrm i\omega j}b_j$ and $z_j=g_j-rg_{j+1}$. Since $g_j=0$ outside $\{1,\ldots,n-1\}$, the sequence $z$ is supported on $\{0,\ldots,n-1\}$ (length $n$), and telescoping $\sum_{\ell\ge j}r^{\ell-j}z_\ell$ recovers $g_j$.

Using $c_0=\cos\omega=\frac12(e^{\mathrm i\omega}+e^{-\mathrm i\omega})$, we write
\[
 (Hg-c_0g)_j
 =\tfrac12 e^{\mathrm i\omega(j+1)}(b_{j+1}-b_j)
 +\tfrac12 e^{\mathrm i\omega(j-1)}(b_{j-1}-b_j).
\]
Both difference sequences have the same $\ell^2$ norm, so the triangle inequality gives $\|Hg-c_0g\|_2^2\le\sum_{j\in\mathbb Z}(b_{j+1}-b_j)^2$. Using the identity $b_{j-1}+b_{j+1}=2\cos(\pi/n)b_j$ for $1\le j\le n-1$ (with $b_0=b_n=0$) gives
\[
 \sum_{j\in\mathbb Z}(b_{j+1}-b_j)^2
 =\sum_{j=1}^{n-1}b_j(2b_j-b_{j-1}-b_{j+1})
 =\bigl(2-2\cos(\pi/n)\bigr)\|b\|_2^2
 =4\sin^2\!\left(\frac{\pi}{2n}\right)\|b\|_2^2.
\]
Since $\|g\|_2=\|b\|_2$ and $n>2\pi k^2$, taking square roots yields
\[
 \frac{\|Hg-c_0g\|_2}{\|g\|_2}
 \le 2\sin\!\left(\frac{\pi}{2n}\right)
 \le\frac{\pi}{n}<\frac{1}{2k^2}.
\]
Decompose $g=g_{\rm Re}+\mathrm i g_{\rm Im}$ and $V=Hg-c_0g=V_{\rm Re}+\mathrm i V_{\rm Im}$ into real and imaginary parts. Since $\|V\|_2^2=\|V_{\rm Re}\|_2^2+\|V_{\rm Im}\|_2^2$ and $\|g\|_2^2=\|g_{\rm Re}\|_2^2+\|g_{\rm Im}\|_2^2$, we have
\[
 \frac{\|V_{\rm Re}\|_2^2+\|V_{\rm Im}\|_2^2}{\|g_{\rm Re}\|_2^2+\|g_{\rm Im}\|_2^2}
 <\frac{1}{(2k^2)^2},
\]
so at least one nonzero part (either $g_{\rm Re}$ or $g_{\rm Im}$) has residual ratio strictly below $1/(2k^2)$. Taking the corresponding real or imaginary part of $z$ produces a nonzero real vector of length $n$ whose quotient—by~\eqref{eq:spectral-residual} and~\eqref{eq:positive-residual}—strictly exceeds $Q_r(v)$ for every nonnegative vector $v\in\mathbb R_{\ge0}^n$. Therefore no strictly positive vector can attain $\lambda_n$ when $n>L_{\max}$.

\emph{Step 4. Taking the maximum over finite dimensions.}
Every $z\in\mathcal Z$ is supported on some finite interval of indices. By Step~1, $Q_r(z)$ is bounded above by the quotient of a strictly positive maximizing block of some length $n$ attaining $\lambda_n$; by Steps~2 and~3, necessarily $1\le n\le L_{\max}$. Conversely, extending any positive eigenvector $v\in(0,\infty)^n$ in the stated set by zero yields an admissible sequence in $\mathcal Z$ with quotient $\lambda_n\le L(r)$. Finally, the candidate set is nonempty because $n=1$ satisfies $P_1 v=0\cdot T_1 v$ for $v=(1)>0$. This proves the formula.
\end{proof}

\subsection{Proof of Corollary~\ref{cor:multiple-signals}}
\label{app:multiple-signals}

\begin{restated}{Corollary~\ref{cor:multiple-signals} (Sharp robustness under repeated signals, restated)}
For every $\kappa\ge1$ and every admissible signal history, the deferred rule produces an execution $S\in\mathcal F_{\kappa-1}(p,w)$ and satisfies
\[
 C(S)\le K_\kappa\le2\sqrt{\kappa}\,\OPTW(p,w).
\]
The bound requires no preset limit on the number of boosts per job. If every activation runs until completion or the cutoff, the uniform factor $2\sqrt{\kappa}$ is sharp even for unit-weight jobs with all signals arriving at a single time.
\end{restated}

\begin{proof}

Each activation (including zero-duration activations) consumes a distinct pending signal record, and by admissibility only finitely many signals arrive in any bounded time interval. Between activations, each uninterrupted interval of WSETF allows an unfinished job to join the floor at most once. Together with at most $n$ job completions, only finitely many scheduling events occur in any bounded interval, so the execution is well defined.

Both WSETF and boosts run at full machine capacity whenever jobs remain. Eligibility guarantees that every boost starts at the floor, and~\eqref{eq:deferred-boost-duration} bounds its duration by $(\kappa-1)e_b^{\rm act}$. Hence $S\in\mathcal F_{\kappa-1}(p,w)$, and Corollary~\ref{thm:floor-boost} immediately yields~\eqref{eq:deferred-multi-signal-robustness}.

If $\kappa=1$, every activation has zero duration; emitting one signal at time $0$ for each of $n$ unit-weight jobs of size $1$ runs WSETF and yields ratio $2n/(n+1)\to 2$.

Assume now that $\kappa>1$, and suppose every activation runs until completion or the cutoff $\kappa e_b^{\rm act}$. Take the unit-weight instance from~\eqref{eq:chain-parameters} with $\beta=\kappa$: group~$k$ ($k=0,\ldots,N$) has $m_k$ jobs of size $p^{(k)}=(1+\delta)H_k$, where $H_k=\kappa^k$ and $0<\delta<\kappa-1$. Let $n=\sum_{k=0}^N m_k$.

Run WSETF with no signals on $[0,n)$. Because all weights are $1$ and all sizes exceed $1$, every job reaches service level $H_0=1$ simultaneously at time $n$. At time $n$, deliver exactly $\ell$ simultaneous signals to each job in group~$\ell$ ($\ell=0,\ldots,N$), and deliver no further signals thereafter. We prove by induction on $k=0,\ldots,N$ that the deferred rule reproduces the exact repeated-boost execution of Section~\ref{sec:floor-boost-sharpness}.

\emph{Stage-$k$ invariant:} At the start of stage~$k$, the surviving jobs are precisely groups $k,\ldots,N$, all sitting at the floor $H_k$; each job in group~$\ell\ge k$ holds exactly $\ell-k$ pending signal records and has not yet used an activation on its current floor visit.

\emph{Base case ($k=0$):} At time $n$, all $n$ jobs sit at $H_0=1$ on their initial floor visit (unused), and each job in group~$\ell$ receives $\ell=\ell-0$ pending records. Thus the invariant holds for $k=0$.

\emph{Inductive step ($k\to k+1$ for $k<N$):} By the invariant, group~$k$ has $0$ pending records and therefore remains at $H_k$, anchoring the floor throughout all activations in stage~$k$. Every job in groups $k+1,\ldots,N$ is eligible, so these jobs activate one at a time in the fixed tie order. Each activated job consumes one pending record (leaving $\ell-k-1$ records), marks its current floor visit as used, and runs to its cutoff $\kappa H_k=H_{k+1}$. Since $p^{(\ell)}\ge p^{(k+1)}=(1+\delta)H_{k+1}>H_{k+1}$, it remains unfinished and strictly above the floor $H_k$, so it cannot activate again during stage~$k$.

Once all jobs in groups $k+1,\ldots,N$ have reached $H_{k+1}$, no eligible jobs remain and WSETF resumes on group~$k$ alone. Group~$k$ completes simultaneously at service level $p^{(k)}<H_{k+1}$, causing the floor to jump to $H_{k+1}$. Every surviving job in groups $k+1,\ldots,N$ thus begins a fresh floor visit at $H_{k+1}$ with $\ell-(k+1)$ pending records remaining, establishing the invariant for stage~$k+1$.

At stage~$N$, every job in group~$N$ has $0$ pending records, so WSETF finishes group~$N$. The resulting execution is identical to that of Section~\ref{sec:floor-boost-sharpness} with cost $C_{\rm all}$ in~\eqref{eq:chain-all}. By Appendix~\ref{app:floor-boost-sharpness}, its ratio $C_{\rm all}/\OPTW$ approaches $2\sqrt{\kappa}$.
\end{proof}

\section{Experimental Setup Details}
\label{app:learning-details}

This appendix documents the trace-selection pipeline, CatBoost training protocol, controlled-input perturbations, and exact event-driven simulation checks underlying Section~\ref{app:experiments}.

\subsection{Trace Selection and Batch Construction}
\label{app:trace-setup}

\paragraph{Alibaba PAI.}
From the PAI v2020 trace~\citep{weng2022mlaas}, we retain successful single-task jobs with one declared instance, a single execution record across all statuses, consistent timestamps, positive runtime (recorded end time minus start time), and a request for one full GPU, using the assigned GPU type solely to select the T4 cohort retrospectively. Using the job-table start time as a submission proxy, we split the submission span chronologically at its $60\%$ and $80\%$ points ($4{,}239{,}918$ and $5{,}344{,}737$ seconds). Excluding $40$ training jobs and $25$ validation jobs whose completions extend past their split boundaries leaves $42{,}105$ training, $13{,}440$ validation, and $11{,}660$ test jobs. A seeded hash assigns synthetic weights $1,2,4$ with probabilities $0.6,0.3,0.1$.

\paragraph{Google Borg.}
We pool all $500$ task-event shards from the May 2011 Borg trace~\citep{wilkes2011google,reiss2011google} and restrict to task index zero of each original job so that multi-task parallel jobs are not overrepresented. We retain a task if it has a recorded priority, a submission within the $29$-day observation window beginning at trace time $600$ seconds, and a clean lifecycle consisting of one submission, one scheduling event, and one successful finish (in that order, with no missing-information flag and positive scheduling-to-completion duration within the window), assigning weight $1+\mathrm{priority}$. Splitting the $29$-day window chronologically at its $60\%$ and $80\%$ points---placing boundary submissions in the later split and requiring every training or validation label to be observed before its split ends---leaves $277{,}419$ training, $104{,}930$ validation, and $90{,}566$ test tasks. On both traces, only submission-time features serve as model inputs, whereas scheduling and completion times provide ground-truth labels only.

\paragraph{Batch construction.}
Within each test day, we sort jobs by submission time (breaking ties by source identifier), partition them into disjoint batches of $64$, and drop any trailing incomplete batch. Day indices are defined as $\lfloor(t+28{,}800)/86{,}400\rfloor$ for trace time $t$ (in seconds) on PAI and counted from the start of the observation window on Borg. This yields $11{,}136$ jobs across $13$ test days ($174$ batches) on PAI and $90{,}304$ tasks across $6$ test days ($1{,}411$ batches) on Borg. An independent seeded hash fixes the tie-breaking order within each batch; all $64$ jobs are available at time zero, and completions are processed before simultaneous signals.

\subsection{Prediction Models and Controlled Inputs}
\label{app:prediction-setup}

\paragraph{Features and CatBoost training.}
We train CatBoost regressors~\citep{prokhorenkova2018catboost} to predict log duration from submission-time features: requested CPU, memory, GPU, task role, and user on PAI; and requested CPU, memory, disk, priority, scheduling class, and user on Borg. All preprocessing is fit strictly on the training split: missing numeric entries are median-imputed with missingness indicators, numeric inputs are standardized after a $\log(1+x)$ transform, categories with fewer than $20$ training examples are pooled, and unseen categories receive a dedicated code.

Hyperparameters are selected by validation RMSE on log duration over tree depth $\{4,6,8\}$, learning rate $\{0.03,0.1\}$, and leaf regularization $\{1,3,10,30\}$, with at most $2{,}000$ trees and early-stopping patience $100$. Under selection seed $20260722$, the selected configurations are $(8,0.1,3)$ on PAI and $(8,0.03,1)$ on Borg. We then train five fits per trace using seeds $20260722$ through $20260726$, retain each fit's best validation iteration, and exponentiate its log-duration predictions.

\paragraph{Controlled-input perturbations.}
To isolate the roles of job weights, forecast alignment, and error direction, we run three controlled variations. For the \emph{unit-weight} control, we keep jobs, predictions, and tie order fixed and recompute $\OPTW$ with all weights set to one. For the \emph{permutation} control, we keep the original weights and randomly permute the raw forecasts within each batch $32$ times per fit, passing identical permutations to all rules. For the \emph{signed-error} experiment, we replace learned forecasts with $\pi_j=(1+\delta)p_j$ for $\delta\in\{-0.10,-0.05,-0.01,0,0.01,0.05,0.10\}$, running each setting once per batch.

\subsection{Simulation Protocol and Statistical Aggregation}
\label{app:simulation-setup}

\paragraph{Baselines and parameter sweeps.}
We compute $\OPTW$ via Smith's rule; the predicted-order baseline serves jobs non-preemptively in nondecreasing order of $\pi_j/w_j$. Using the same five CatBoost test fits, the \emph{cutoff sweep} fixes the checkpoint at $\pi_j/4$ and varies the cutoff $\lambda\pi_j$ across $\lambda\in\{1,2,4,8\}$, while the \emph{activation sweep} fixes $\beta=4$ and varies the per-job boost cap over $\{1,2,3,4,6,8\}$ (requiring a return to the floor before each additional boost).

\paragraph{Exact event simulation and verification.}
To eliminate floating-point drift, the event-driven simulator clears denominators and tracks integer service levels. Peak relative lead $L$ is evaluated at the left limit of each boost endpoint; for the rate-based rule, where rates are constant between completions, we check both endpoint limits of normalized service ratios (taking the right limit at time zero). On every run, total weighted completion time is cross-checked against the pairwise decomposition~\eqref{eq:pairwise-cost-decomposition}. As an independent audit, we also run a separate exact-rational simulator on the first batch of every test day for the first fit across all four rules ($76$ checks total). For the sensitivity check on $T$, we include $i\in A_j$ only when $w_iw_j\bigl(h_j(C_i)-\min\{s_i,s_j\}\bigr)>10^{-5}\OPTW$.

\paragraph{Aggregation and day-level bootstrap.}
We average $R$ across the five fits within each batch and then across batches; for P95, we compute the 95th percentile across batches within each fit and average the five values. All paired differences $R_2-R_1$ are computed prior to rounding. To quantify uncertainty across test days, we resample whole test days with replacement $2{,}000$ times (seed $20260722$)---retaining all batches and fits within each sampled day---and report the $2.5$th and $97.5$th percentiles of the resulting mean differences.

\FloatBarrier
\phantomsection
\pdfbookmark[0]{References}{references}

\bibliographystyle{plainnat}
\bibliography{references}
\end{document}